%% file: main.tex
\documentclass[11pt,a4paper]{article}
\usepackage{massworld}
\input{report-config}

\begin{document}
\makereporttitle
\input{sections/00-abstract}

\par\vspace{2pt}
\begin{minipage}{\linewidth}
\centering
\includegraphics[width=\linewidth]{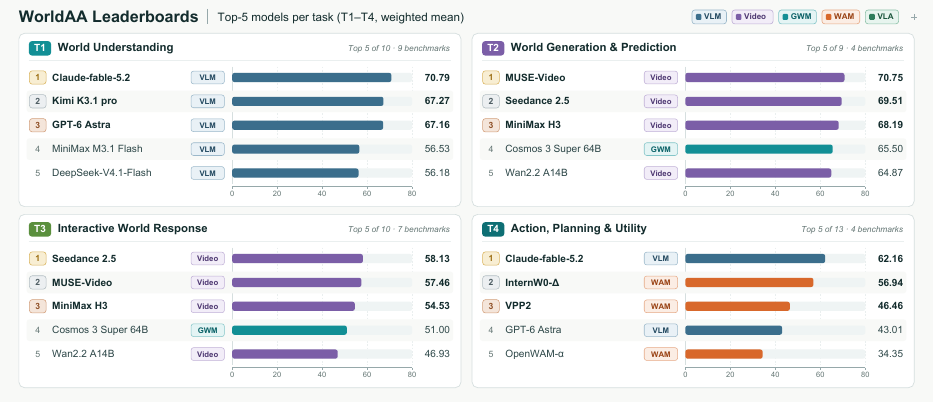}
\captionsetup{aboveskip=6pt,belowskip=0pt}
\captionof{figure}{Top-5 model rankings across the four \mbox{WorldAA} task categories (T1--T4, weighted mean scores on a shared 0--80 scale, colored by model paradigm).}
\label{fig:worldaa-leaderboards}
\end{minipage}
\clearpage

% Optional for a long report; uncomment all three lines for a contents page.
% \clearpage
% \tableofcontents
% \clearpage

\input{sections/01-introduction}

% Each major chapter has its own editable source file.
% Use \FloatBarrier to keep floats within their chapter without forcing new pages.
\FloatBarrier
\input{sections/02-tasks-and-capabilities}
\FloatBarrier
\input{sections/03-evaluation-framework}
\FloatBarrier
\input{sections/04-results-and-findings}
\FloatBarrier
\input{sections/05-implications-and-directions}
\FloatBarrier
\input{sections/06-references}
\clearpage
\input{sections/07-appendix}
\end{document}

%% file: report-config.tex
\renewcommand{\ReportTitle}{WorldAA: A Unified Framework for World Model Evaluation and Capability Analysis}
\renewcommand{\ReportPDFTitle}{WorldAA: A Unified Framework for World Model Evaluation and Capability Analysis}
\renewcommand{\ReportAuthors}{Junshu~Pan\textsuperscript{1,2,*}, Zhixiang~Zhou\textsuperscript{1,2,*}, Xingyu~Hu\textsuperscript{1,2,*}, Wenhan~Wang\textsuperscript{1,2,*}, Kejia~Bian\textsuperscript{1,2}, Xiaoyang~Yuan\textsuperscript{1,2}, Ji~Zhao\textsuperscript{1,2}, Yuanshi~Wang\textsuperscript{1,2}, Zongkai~Liu\textsuperscript{1,2}, Ningxin~Hu\textsuperscript{1,2}, Tiancheng~Yu\textsuperscript{1,2}, Tiancheng~Han\textsuperscript{1,2}, Jiayin~Chen\textsuperscript{1,2}, Kaipeng~Zhang\textsuperscript{2}, Bin~Fu\textsuperscript{2}, Tianxing~Chen\textsuperscript{3}, Yu~Qiao\textsuperscript{2}, Qiaosheng~Zhang\textsuperscript{1,2,\textdagger}, Wenqi~Shao\textsuperscript{1,2,\textdagger}}
\renewcommand{\ReportPDFAuthors}{Junshu Pan, Zhixiang Zhou, Xingyu Hu, Wenhan Wang, Kejia Bian, Xiaoyang Yuan, Ji Zhao, Yuanshi Wang, Zongkai Liu, Ningxin Hu, Tiancheng Yu, Tiancheng Han, Jiayin Chen, Kaipeng Zhang, Bin Fu, Tianxing Chen, Yu Qiao, Qiaosheng Zhang, Wenqi Shao}
\renewcommand{\ReportAffiliations}{\textsuperscript{1}MassLab@SII\quad
  \textsuperscript{2}Shanghai Innovation Institute\quad
  \textsuperscript{3}The University of Hong Kong\\
  \textsuperscript{*}Equal contribution\quad
  \textsuperscript{\textdagger}Corresponding authors: \href{mailto:\ReportContact}{\ReportContactText}}
\renewcommand{\ReportContact}{wqshao@sii.edu.cn,zhangqiaosheng@sii.edu.cn}
\renewcommand{\ReportContactText}{\{wqshao, zhangqiaosheng\}@sii.edu.cn}
\renewcommand{\ReportLeaderboardURL}{https://worldaa.sii.sh.cn/}
\renewcommand{\ReportCodeURL}{https://github.com/MassLab-SII/WorldAAKit}
\renewcommand{\ReportPDFKeywords}{world models, foundation models, video generation, embodied AI, unified evaluation, WorldAAKit, capability analysis}
\renewcommand{\ReportBrand}{WorldAA}
\renewcommand{\ReportInstituteLogo}{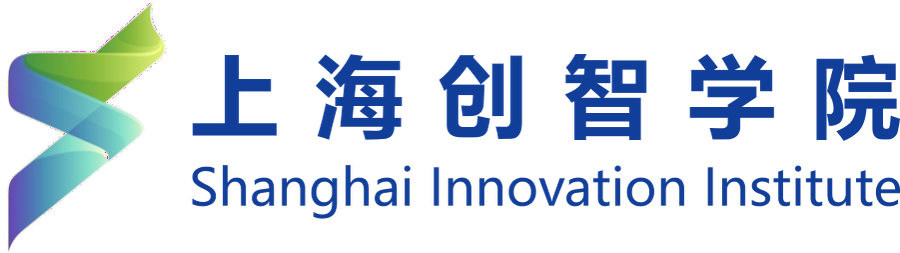}

%% file: sections/00-abstract.tex
\begin{abstract}
World modeling is increasingly pursued across diverse model paradigms, including general world models, world action models, vision-language-action policies, video generation models, and foundation models. However, heterogeneity in evaluation protocols, model interfaces, and execution environments hinders systematic comparison across these paradigms. To address this challenge, we introduce World Artificial Analysis (WorldAA), a unified evaluation framework that characterizes world modeling capabilities across four task categories and eight capability dimensions. WorldAA is implemented through WorldAAKit, a modular and extensible toolkit that automates model–benchmark matching while preserving native evaluation protocols and result traceability. We evaluate 20 models across 24 benchmarks and propose the WorldAA Index to disentangle performance on supported tasks from coverage-aware overall performance. Our results reveal growing overlap in task capabilities across model paradigms, yet their relative strengths remain task-dependent. Foundation models rival specialized policies on selected manipulation tasks, while strong world understanding and planning do not necessarily translate into reliable physical execution. Similarly, high visual generation quality and strong single-task performance do not imply accurate physical dynamics or robust long-horizon execution. These findings highlight the importance of evaluating both world modeling capabilities and their utility for interaction and downstream task execution.
\end{abstract}

%% file: sections/01-introduction.tex
\section{Introduction}
\label{sec:introduction}

World models have emerged as a prominent and promising field in artificial intelligence, with the potential to enable intelligent systems to understand their environments, anticipate future states, simulate the consequences of actions, and plan toward goals. These capabilities have broad implications for robotics~\citep{guo2025ctrlworld}, autonomous driving~\citep{russell2025gaia2}, virtual environment generation~\citep{hunyuanworld2025}, and agent training~\citep{hafner2025dreamer4}. Recent advances have substantially expanded dedicated world model research along multiple directions. Interactive environment generators such as Genie demonstrate the potential of action-conditioned world simulation~\citep{bruce2024genie}. Latent-space world models such as V-JEPA~2 learn predictive representations that support action planning~\citep{assran2025vjepa2}. General world foundation platforms such as Cosmos facilitate adaptation to physical AI applications~\citep{agarwal2025cosmos}, while world action models such as DreamZero extend world modeling to robotic control by jointly predicting future observations and actions~\citep{ye2026worldaction}.

\begin{figure}[!htb]
\centering
\includegraphics[width=\linewidth]{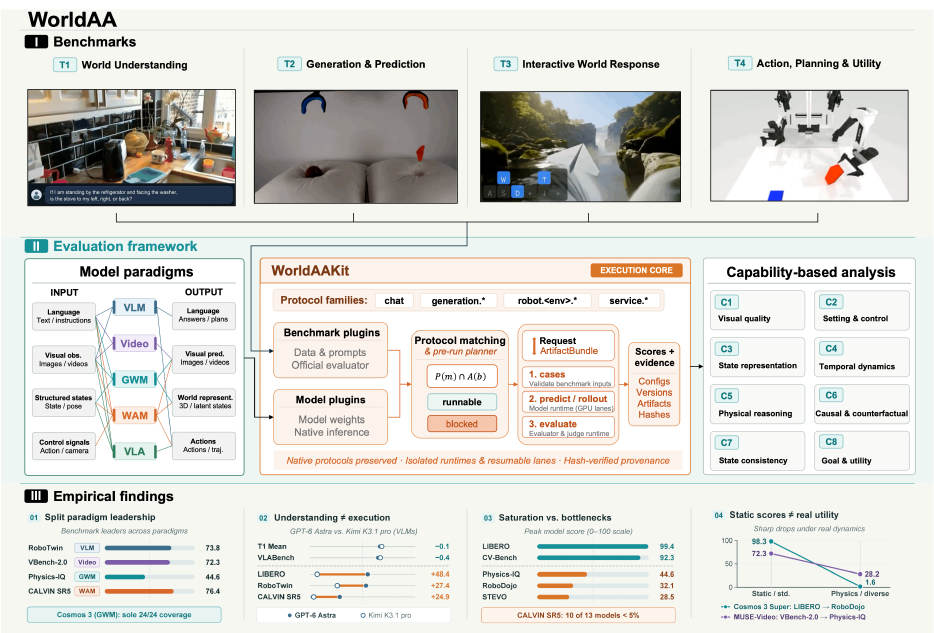}
\caption{Overview of the \mbox{WorldAA} cross-paradigm evaluation framework. \textbf{Top:} Four task categories (T1--T4) across 24 benchmarks organize evaluation from world understanding and future-state prediction through interactive response to goal-directed action, planning, and utility. \textbf{Middle:} \mbox{WorldAAKit} connects five heterogeneous model paradigms (20 models) and benchmark plugins via protocol matching, isolated execution, and traceable artifact bundles, enabling comparative analysis across eight capability dimensions (C1--C8). \textbf{Bottom:} Four empirical takeaways highlight split paradigm leadership across benchmarks, understanding--execution divergence in foundation models, visual and single-task saturation versus deep physical and long-horizon bottlenecks, and sharp performance drops from static scores to dynamic downstream utility.}
\label{fig:worldaa-overview}
\end{figure}

Alongside these dedicated world models, other technical paradigms are increasingly taking on world modeling tasks. General video generation models address visual prediction and simulation~\citep{brooks2024sora,wiedemer2025videomodels}, vision-language-action policies target closed-loop embodied control, and foundation models have moved beyond spatial and physical reasoning to achieve competitive performance on embodied planning and robotic manipulation when equipped with appropriate interaction interfaces~\citep{zhang2026unexpected,yuan2026openrua,wang2026justrua}. As a result, capabilities traditionally associated with specialized world models and embodied policies are emerging across multiple technical paradigms, blurring conventional boundaries between them. This shift motivates a central research question:
\begin{quote}
\emph{How do heterogeneous technical paradigms compare in their world modeling capabilities, and what do these differences imply for future world models?}
\end{quote}

Answering this question requires comparing different technical paradigms in a common evaluation framework. However, existing evaluations remain largely fragmented as each paradigm uses different interfaces and is evaluated on separate benchmarks. For example, foundation models such as GPT-6 Astra~\citep{gpt6astra_2026} and Claude-fable-5.2~\citep{claudefable52_2026} are primarily evaluated on spatial and physical reasoning benchmarks such as VSI-Bench~\citep{vsi} and PhysBench~\citep{physbench}, and rely on dedicated interaction interfaces when applied to robotic tasks. Video generation models such as MUSE-Video~\citep{musevideo_2026} and Seedance~2.5~\citep{seedance25_2026} synthesize future frames from text prompts or initial visuals and are typically judged on video quality and physical plausibility in benchmarks such as VBench-2.0~\citep{vbench2} and Physics-IQ Verified~\citep{physicsiqverified}. General world models such as LingBot-World~2.0~\citep{lingbotworld2_2026} and Cosmos~3~\citep{cosmos3_2026} take camera trajectories or action sequences and are evaluated on interactive simulation and physical prediction benchmarks such as WBench~\citep{wbench} and PhyGround~\citep{phyground}. Meanwhile, specialized embodied policies such as InternW0-$\Delta$~\citep{internw0_2026} and $\pi$0.5~\citep{pi05_2025} depend on specific robot embodiments and simulators, and are evaluated almost exclusively on closed-loop manipulation benchmarks such as LIBERO~\citep{libero} and RoboTwin~2.0~\citep{robotwin}. As a result, existing evaluations cannot provide a comprehensive view of how these paradigms compare or whether strong performance on one task carries over to others.

To address these challenges, we introduce \textbf{World Artificial Analysis (\mbox{WorldAA})}, a unified evaluation framework for world models and related AI systems (\Cref{fig:worldaa-overview}). \mbox{WorldAA} evaluates heterogeneous technical paradigms through measurable task outcomes using two complementary views (\Cref{sec:tasks-and-capabilities}). The first defines four task categories, T1--T4, covering \emph{World Understanding}, \emph{World Generation and Prediction}, \emph{Interactive World Response}, and \emph{Action, Planning and Task Utility}. The second defines eight capability dimensions, C1--C8, spanning visual quality, condition and control adherence, world state representation and evolution, physical and causal reasoning, world state consistency, and practical task utility. Since a single task may probe multiple capabilities and the same capability can be assessed across task categories, this design separates evaluation task types from the capabilities being measured. We implement this framework in \textbf{\mbox{WorldAAKit}}, a plugin-based evaluation toolkit (\Cref{sec:evaluation-framework}). In \mbox{WorldAAKit}, heterogeneous models and benchmarks are decoupled as independent plugins communicating through standardized interaction protocols. A planner automatically checks compatibility from declared protocols before execution, and each plugin runs in its own isolated environment while preserving native task configurations, simulators, judges, and scoring rules. As a result, new models and benchmarks can be adapted rapidly without modifying the framework core, with full configurations and evaluation artifacts recorded for reproducibility.

Using \mbox{WorldAA}, we conduct a systematic evaluation of 20 models
across five model paradigms and 24 benchmarks
(\Cref{sec:capability_analysis}), spanning vision-language, video generation, general world, world action, and vision-language-action models. We aggregate results into the \textbf{\mbox{WorldAA} Index} under three complementary views: \emph{Specialization} averages weighted scores over each model's evaluated benchmarks, \emph{Versatility} weights performance across all 24 benchmarks, and \emph{Balanced} combines both equally. Across these rankings (\Cref{fig:worldaa-leaderboards}), Cosmos~3 Super 64B ranks first under Balanced and Versatility as the only family covering all four task categories, while Claude-fable-5.2 leads under Specialization, followed by video generation models such as MUSE-Video and Seedance~2.5 and specialized embodied policies led by InternW0-$\Delta$. At the task level, foundation models dominate T1 and compete on selected T4 manipulation tasks, video generation models lead T2 and T3 overall rankings, general world models provide the broadest coverage alongside strengths in interactive control and embodied motion, and specialized WAM and VLA policies remain strongest on standardized and long-horizon execution. Building on these rankings, we summarize four main takeaways below.

\begin{calloutbox}[Key Takeaways]
\small
\begin{enumerate}[leftmargin=1.5em,itemsep=2.5pt,topsep=1pt,label=\textbf{\arabic*.}]
  \item \textbf{Task coverage increasingly overlaps across model
paradigms, but capability leadership remains distributed.}
  Foundation models and video generation models have entered world modeling with competitive capabilities. For example, Claude-fable-5.2 reaches 73.8\% on RoboTwin~2.0, surpassing all specialized models led at 69.2\%, and MUSE-Video leads occluded state evolution on STEVO-Bench at 28.5\% compared with 18.6\% for the top general world model. While Cosmos~3 is currently the only family able to complete all 24 benchmarks across T1--T4 within one model, top scores remain scattered across different paradigms, showing that modeling approaches stay sharply divided even as task coverage broadens.

  \item \textbf{For foundation models, strong world understanding does not guarantee physical execution.}
  Leading foundation models match or surpass specialized policies on selected bimanual and diverse manipulation benchmarks, reaching up to 73.8\% on RoboTwin~2.0 and 22.5\% Avg.\ SR on RoboDojo, yet lag on standardized tasks at 0.2\%--64.2\% on LIBERO versus 93.2\%--99.4\% for specialized models as well as on long-horizon chains. Moreover, foundation models with nearly identical understanding and planning scores can still differ by 48.4 percentage points on LIBERO and 27.4 points on RoboTwin~2.0, showing that understanding does not directly translate into control.

  \item \textbf{Current models excel at visual fidelity and simple single-step tasks, but struggle with physical accuracy, dynamics, interaction, and long-horizon execution.}
  Basic visual understanding, reaching 84.4\%--92.3\% on CV-Bench across all ten T1 models, along with perceptual quality, temporal smoothness, and standardized single tasks at 93.2\%--99.4\% on LIBERO across specialized models, is approaching saturation. Deeper capabilities remain clear bottlenecks. Top scores reach only 44.6 on Physics-IQ Verified and 28.5\% on STEVO-Bench, interactive control remains uneven, 10 of 13 models fall below 5\% on five-step CALVIN SR$_5$ chains, and RoboDojo average success rates peak at 32.1\% under comparable third-party evaluation.

  \item \textbf{Downstream task utility is a critical dimension of
world model evaluation.}
  Static visual quality and isolated single-task scores do not reliably reflect whether a world model improves real-world performance, as shown by top video generation models ranking last on physical accuracy and strong LIBERO models dropping sharply on diverse or multi-step tasks. Future evaluations should assess both the accuracy of world modeling and its usefulness in downstream tasks. Improving physical accuracy, control responsiveness, and reliability over longer interactions remains an important direction for model development.
  %On the model side, foundation models need System~2 / System~1 architectures to address inference latency and environment-grounded self-improvement to close execution gaps, while generative and specialized world models must improve physical fidelity, action control, and long-horizon reliability. On the evaluation side, benchmarks should pair intrinsic physical and causal tests with controlled downstream task-utility and multi-step closed-loop protocols.
\end{enumerate}
\end{calloutbox}

In summary, this report makes three main contributions:

\begin{itemize}[leftmargin=*]
  \item \textbf{WorldAA: a unified framework for world model evaluation (\Cref{sec:tasks-and-capabilities}).}
  We establish a common evaluation framework
  that accommodates different world modeling paradigms through four task categories (T1--T4) and eight capability dimensions (C1--C8). WorldAA and WorldAA Index enable systematic comparisons across technical paradigms and a more detailed understanding of their capabilities beyond individual benchmark scores.

  \item \textbf{WorldAAKit: an extensible, plugin-based evaluation toolkit for heterogeneous models and benchmarks (\Cref{sec:evaluation-framework}).}
  We develop a plugin-based toolkit in which models and benchmarks are decoupled as independent plugins communicating through standardized interaction protocols. WorldAAKit handles interface differences and runtime isolation via automatic compatibility checking while preserving native benchmark protocols and result traceability, allowing new models and benchmarks to be adapted rapidly without modifying the framework core.

  \item \textbf{A systematic empirical study of world modeling capabilities across technical paradigms (\Cref{sec:capability_analysis}).}
  We evaluate 20 models across five technical paradigms on 24 benchmarks, examining their relative strengths, limitations, and the relationships between world understanding, generation, interaction, and embodied execution. Our findings show that different paradigms now handle overlapping sets of tasks while retaining distinct strengths, alongside uneven progress across capability dimensions and persistent gaps between modeling performance and practical task utility, providing insights into future world model development and evaluation (\Cref{sec:implications-and-directions}).
\end{itemize}

%% file: sections/02-tasks-and-capabilities.tex
% Approved English manuscript from conversation 6b05104c-bf7c-83ec-a330-c9b50a3886fe.

\section{Task and Capability Taxonomy}

\label{sec:tasks-and-capabilities}

\begin{figure}[!htbp]
\centering
\includegraphics[width=\linewidth]{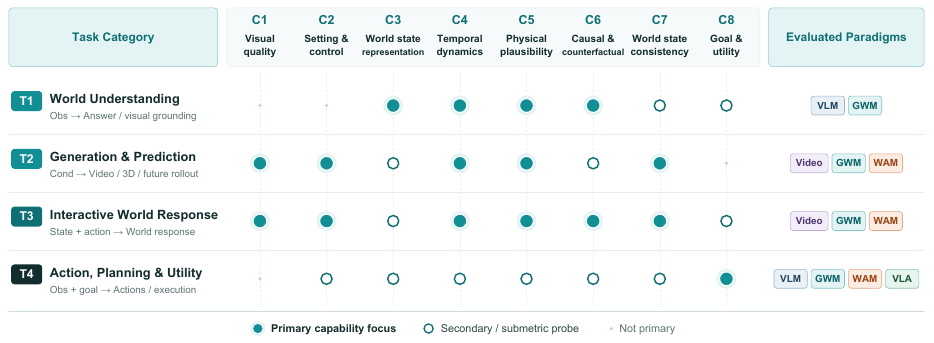}
\caption{Unified \mbox{WorldAA} task-and-capability taxonomy decoupling the four task categories (T1--T4), which partition benchmarks by primary objective and I/O form, from the eight capability dimensions (C1--C8), alongside evaluated paradigm coverage across 20 models and five categories.}
\label{fig:chapter2-1}
\end{figure}

\mbox{WorldAA} organizes evaluation across diverse technical paradigms within a single taxonomy (\Cref{fig:chapter2-1}). It pairs four \textbf{task categories} (T1--T4, \Cref{sec:task-hierarchy}), which partition benchmarks by primary objective and input--output form, with eight \textbf{capability dimensions} (C1--C8, \Cref{sec:core-capabilities}), which break down performance across visual quality, control adherence, state dynamics, physical and causal reasoning, consistency, and downstream utility. Because a benchmark can test multiple capabilities and the same capability can appear across task categories, this structure allows models with different designs and training objectives to be compared on a common basis, while \mbox{WorldAAKit} handles execution and scoring (\Cref{sec:evaluation-framework}).

\subsection{Task Categories}

\label{sec:task-hierarchy}

From a functional perspective, world modeling encompasses understanding observed world states, generating and predicting future states, modeling environmental responses to external interventions, and applying world knowledge to goal-directed decision-making and execution. \mbox{WorldAA} accordingly organizes evaluation into four task categories, denoted as T1--T4: \emph{World Understanding}, \emph{World Generation and Prediction}, \emph{Interactive World Response}, and \emph{Action, Planning, and Task Utility} (\Cref{fig:chapter2-1} and \Cref{tab:task-classes}). Together, T1--T4 trace a functional progression from interpreting and predicting the world to simulating responses under intervention and translating world knowledge into goal-directed action. A single model may span multiple task categories, and models built under different technical paradigms may be evaluated side by side within the same category.

\begin{table}[!htbp]
\centering
\small
\caption{Definitions and primary outputs of the four task categories.}
\label{tab:task-classes}
\begingroup
\setlength{\tabcolsep}{5pt}
\renewcommand{\arraystretch}{1.18}
\begin{tabularx}{\linewidth}{@{}>{\raggedright\arraybackslash}p{0.24\linewidth}>{\raggedright\arraybackslash}p{0.29\linewidth}Y@{}}
\toprule
\textbf{Task Category} & \textbf{Fundamental Question} & \textbf{Primary Output} \\
\midrule
T1. World Understanding & What is the world like? & Answers, judgments, visual grounding, and structured information \\
T2. World Generation and Prediction & How might the world evolve? & Images, videos, 3D scenes, or future states \\
T3. Interactive World Response & How does the world change in response to a given intervention? & Action- or control-conditioned world states \\
T4. Action, Planning, and Task Utility & How should an agent act to achieve a goal? & Actions, trajectories, plans, or task execution outcomes \\
\bottomrule
\end{tabularx}
\endgroup
\end{table}

% To maintain a clean partition across multi-faceted benchmarks, each selected benchmark is assigned to a single primary task category according to its main evaluation objective, input conditions, and expected outputs; its submetrics can still probe multiple capability dimensions. The experimental scope of this report comprises 24 benchmarks with publicly documented protocols and recorded evaluation results: 9 in T1, 4 in T2, 7 in T3, and 4 in T4.

\subsubsection*{T1. World Understanding}

World Understanding evaluates how accurately a model perceives, interprets, and reasons about observed world states and their underlying relationships. Given images, videos, or other environmental observations, the model must extract relevant state information, including object properties, spatial structures, motion states, physical relationships, and causal dependencies between events, and express its understanding through answers, judgments, visual grounding, or structured outputs.

By isolating perception and reasoning over given observations from visual synthesis or physical actuation, this category establishes a baseline for how well a model interprets the world before generating futures or taking actions. Representative tasks include visual question answering, spatial reasoning, physical commonsense reasoning, temporal event understanding, and embodied scene understanding; the 9 selected benchmarks are summarized in \Cref{tab:t1-benchmarks}.

\par\medskip
\noindent\begin{minipage}{\linewidth}
\centering
\small
\captionsetup{hypcap=false}
\captionof{table}{Benchmarks for T1: World Understanding.}
\label{tab:t1-benchmarks}
\begingroup
\setlength{\tabcolsep}{5pt}
\renewcommand{\arraystretch}{1.18}
\begin{tabularx}{\linewidth}{@{}>{\raggedright\arraybackslash}p{0.52\linewidth}Y@{}}
\toprule
\textbf{Benchmark / protocol} & \textbf{Evaluation focus} \\
\midrule
CV-Bench~\citep{cvbench} & 2D and 3D visual and spatial reasoning \\
MMSI-Bench~\citep{mmsi} & Multi-image spatial reasoning \\
VSI-Bench~\citep{vsi} & Video-based 3D spatial understanding \\
Video-MME-v2~\citep{videommev2} & Comprehensive video understanding \\
CLEVRER~\citep{clevrer} & Temporal, causal, and counterfactual video reasoning \\
PhysBench~\citep{physbench} & Physical world understanding \\
EmbSpatial-Bench~\citep{embspatial} & Spatial understanding for embodied tasks \\
PIO (S1/S2)~\citep{pio} & Multi-stage embodied visual grounding \\
VLABench~\citep{vlabench} & Embodied task understanding and static skill-sequence planning \\
\bottomrule
\end{tabularx}
\endgroup
\end{minipage}
\par\medskip

\subsubsection*{T2. World Generation and Prediction}

World Generation and Prediction assesses a model's ability to construct world representations and roll forward their evolution. Conditioned on textual descriptions, initial observations, historical frames, or structured prompts, the model generates corresponding images, videos, 3D scenes, or predicted future states.

World Understanding evaluates interpretation of existing observations; T2 requires a model to manifest its world knowledge directly in generated or predicted outputs. Assessment therefore looks beyond perceptual quality and prompt alignment to examine spatial plausibility, object state continuity, dynamic transitions, and adherence to physical constraints. Representative tasks include text-to-video generation, image-to-video generation, future-frame prediction, physical process generation, and 3D scene generation, covered by the 4 benchmarks in \Cref{tab:t2-benchmarks}.

\par\medskip
\noindent\begin{minipage}{\linewidth}
\centering
\small
\captionsetup{hypcap=false}
\captionof{table}{Benchmarks for T2: World Generation and Prediction.}
\label{tab:t2-benchmarks}
\begingroup
\setlength{\tabcolsep}{5pt}
\renewcommand{\arraystretch}{1.18}
\begin{tabularx}{\linewidth}{@{}>{\raggedright\arraybackslash}p{0.52\linewidth}Y@{}}
\toprule
\textbf{Benchmark / protocol} & \textbf{Evaluation focus} \\
\midrule
VBench-2.0 (T2V)~\citep{vbench2} & Intrinsic faithfulness of generated videos \\
WorldModelBench (T2V/I2V)~\citep{worldmodelbench} & World modeling in generated videos \\
PhyGround~\citep{phyground} & Physical reasoning in generated world dynamics \\
Physics-IQ Verified~\citep{physicsiqverified} & Physical consistency of predicted video continuations \\
\bottomrule
\end{tabularx}
\endgroup
\end{minipage}
\par\medskip

\subsubsection*{T3. Interactive World Response}

Interactive World Response evaluates whether a model can simulate changes in world state under explicit external actions, control signals, or environmental interventions. Given the current state and specified interaction conditions, the model must generate the resulting environmental evolution while preserving coherent spatial geometry, object states, and physical relationships.

Compared with unconditional or loosely prompted generation in T2, T3 centers on the coupling between an external intervention and its consequences. The core question is whether the simulated world responds faithfully to a prescribed action, beyond producing visually smooth output. Representative tasks span action-conditioned video generation, controllable world simulation, viewpoint control, interactive navigation, robotic manipulation video generation, object state editing, and persistent interactive simulation (\Cref{tab:t3-benchmarks}).

\par\medskip
\noindent\begin{minipage}{\linewidth}
\centering
\small
\captionsetup{hypcap=false}
\captionof{table}{Benchmarks for T3: Interactive World Response.}
\label{tab:t3-benchmarks}
\begingroup
\setlength{\tabcolsep}{5pt}
\renewcommand{\arraystretch}{1.18}
\begin{tabularx}{\linewidth}{@{}>{\raggedright\arraybackslash}p{0.52\linewidth}Y@{}}
\toprule
\textbf{Benchmark / protocol} & \textbf{Evaluation focus} \\
\midrule
STEVO-Bench~\citep{stevo} & State evolution under occlusion and observation changes \\
WBench~\citep{wbench} & Multi-turn interactive video generation \\
EWMBench~\citep{ewmbench} & Scene, motion, and semantic quality in embodied videos \\
DreamGen Bench~\citep{dreamgen} & Instruction following and physical plausibility \\
WorldOlympiad~\citep{worldolympiad} & Physical faithfulness, geometric consistency, and interaction fidelity \\
RBench~\citep{rbench} & Embodied video generation quality \\
World-in-World~\citep{worldinworld} & Closed-loop world-model responses across embodied tasks \\
\bottomrule
\end{tabularx}
\endgroup
\end{minipage}
\par\medskip

\subsubsection*{T4. Action, Planning, and Task Utility}

Action, Planning, and Task Utility shifts the evaluation lens from simulating world states to achieving concrete task objectives. Given environmental observations, goals, and task constraints, the model is evaluated on its ability to infer executable actions or action sequences, or to supply world representations that improve downstream policies and control.

Here, world knowledge is judged by its operational utility, namely whether the resulting actions, plans, or representations reliably drive task completion in interactive or simulated settings. Representative tasks include robotic manipulation, action trajectory prediction, embodied navigation, long-horizon task planning, closed-loop execution, and world-model-assisted policy learning, evaluated through the 4 benchmarks in \Cref{tab:t4-benchmarks}.

\par\medskip
\noindent\begin{minipage}{\linewidth}
\centering
\small
\captionsetup{hypcap=false}
\captionof{table}{Benchmarks for T4: Action, Planning, and Task Utility.}
\label{tab:t4-benchmarks}
\begingroup
\setlength{\tabcolsep}{5pt}
\renewcommand{\arraystretch}{1.18}
\begin{tabularx}{\linewidth}{@{}>{\raggedright\arraybackslash}p{0.52\linewidth}Y@{}}
\toprule
\textbf{Benchmark / protocol} & \textbf{Evaluation focus} \\
\midrule
CALVIN~\citep{calvin} & Language-conditioned sequential robot manipulation \\
LIBERO~\citep{libero} & Knowledge transfer in robot manipulation \\
RoboTwin 2.0~\citep{robotwin} & Bimanual manipulation under domain randomization \\
RoboDojo (Sim)~\citep{robodojo} & Generalist robot manipulation in simulation \\
\bottomrule
\end{tabularx}
\endgroup
\end{minipage}
\par\medskip

\subsection{Capability Dimensions}

\label{sec:core-capabilities}

While T1--T4 organize benchmarks by evaluation task type, the eight capability dimensions (C1--C8) define the specific aspects of world modeling measured across those tasks. Each dimension is grounded in concrete, measurable task outcomes so that the taxonomy applies uniformly across technical paradigms (\Cref{fig:chapter2-1}).

\textbf{C1. Visual Quality.} Assesses the clarity, naturalness, and visual stability of generated images and videos. Relevant signs of poor visual quality include artifacts, distortions, and flickering.

\textbf{C2. Setting and Control Adherence.} Assesses whether outputs conform to the scene specification and respond as requested to external controls. \emph{Setting adherence} covers the specified content, object attributes, relationships, and environmental conditions, while \emph{control adherence} covers responses to prescribed actions, camera commands, and other interventions.

\textbf{C3. World State Representation.} Assesses how accurately a model identifies, describes, or represents the world at a given time. This includes object identities, attributes, quantities, spatial relationships, geometric structures, and states of objects and their environment. The dimension applies both to interpreting observations and to representing world states in generated outputs.

\textbf{C4. Temporal Dynamics.} Assesses how accurately a model interprets, represents, or predicts changes over time. It covers event order, motion trajectories, changes in speed, action sequences, and transitions between world states.

\textbf{C5. Physical Reasoning and Plausibility.} Assesses whether a model reasons correctly about physical events and whether its predictions or generated outputs follow physical laws. Examples include whether contact produces realistic motion, whether an object remains supported, and whether a collision has a physically plausible outcome. In capability reporting, \mbox{WorldAA} separates \emph{Physical Understanding} (C5-U), which evaluates reasoning about physical processes, from \emph{Physical Generation} (C5-G), which evaluates the plausibility of generated physical dynamics (\Cref{app:capability-mapping}).

\textbf{C6. Causal and Counterfactual Reasoning.} Assesses whether a model can identify what caused an event and infer how the outcome would change under a different condition or intervention. For example, a model may be asked whether a cube would still move if the gripper passed without touching it.

\textbf{C7. World State Consistency.} Assesses whether world states remain coherent across time, viewpoints, occlusion, and revisits. Object identities and persistent scene properties should remain consistent, and changes in state should agree with earlier observations and intervening events.

\textbf{C8. Goal Achievement and Downstream Utility.} Assesses how effectively a model supports a specified goal. Depending on the task, evaluation may examine action selection, trajectory or plan quality, execution success, or the usefulness of a world representation to a downstream policy. In our capability reporting, offline planning and closed-loop execution are reported separately.

To connect benchmarks to these dimensions without conflating distinct signals, \mbox{WorldAA} maps granular question types and submetrics, where available, directly to the capabilities they measure (\Cref{app:capability-mapping}). \Cref{sec:evaluation-framework} describes how this taxonomy is implemented through the plugin-based \mbox{WorldAAKit} execution pipeline to run, verify, and organize evaluations across heterogeneous models.

%% file: sections/03-evaluation-framework.tex
% Chapter 3: Unified Evaluation Framework (WorldAAKit)

\section{Unified Evaluation Framework}

\label{sec:evaluation-framework}

The task categories and capability dimensions in \Cref{sec:task-hierarchy} specify what WorldAA evaluates. This chapter describes \href{https://github.com/MassLab-SII/WorldAAKit}{WorldAAKit}, the evaluation framework that implements this specification through protocol-driven model–benchmark matching, isolated execution, and reproducible result recording.

Existing toolkits for language and multimodal models standardize evaluation around text exchanges. World models span heterogeneous interfaces: vision-language models answer questions, video models generate frames conditioned on prompts or trajectories, and policies output actions in simulators. A unified evaluation framework must accommodate this diversity without forcing all systems through a single interface or degrading tasks to fit model limitations.

WorldAAKit separates three concerns. First, compatibility is determined solely by explicitly named protocols, so that a model and benchmark interact only when they share a complete specification of inputs, outputs, and semantics. Second, compatibility is verified by a planner before execution, ensuring unsupported pairs are reported with their cause rather than silently degraded. Third, every result records the configuration, versions, and artifacts that produced it, addressing the well-documented gap in reproducibility where unreported details alter scores.

\subsection{Architecture}

\label{sec:architecture}

\begin{figure}[!htbp]
\centering
\includegraphics[width=\linewidth]{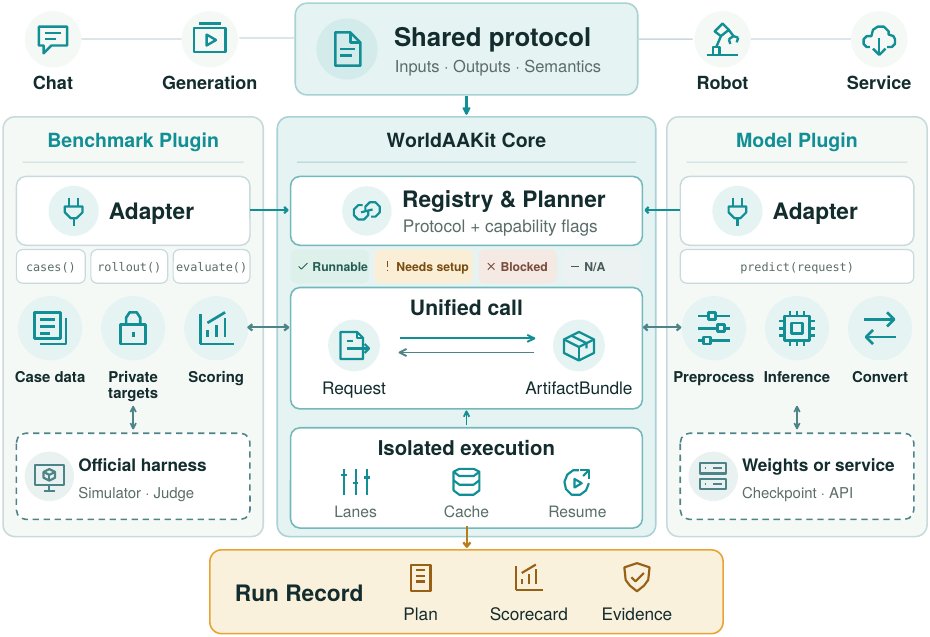}
\caption{Architecture of WorldAAKit. Model and benchmark plugins communicate through protocols. The core matches compatibility, executes calls via a unified interface, and records artifacts. Dashed boxes denote external runtimes.}
\label{fig:chapter3-1}
\end{figure}

WorldAAKit separates a framework core from model and benchmark plugins (\Cref{fig:chapter3-1}). Plugins interact only through \emph{protocols}—named specifications of inputs, outputs, and semantics. A model plugin declares which protocols it implements; a benchmark plugin declares which it accepts. The pair is evaluable if they share a protocol with compatible capability flags. The framework does not maintain compatibility tables or convert between protocols. Consequently, onboarding a new model or benchmark requires implementing only a standalone plugin that declares its supported protocols, which automatically matches all compatible counterparts without modifying the framework core or existing plugins.

Protocols span four families: chat for text responses, generation protocols for image and video synthesis, robot protocols for action outputs in simulators, and service protocols for endpoint-based evaluation. Each protocol is complete, fixing coordinate frames, units, rotation conventions, and control semantics, so that superficially similar interfaces with different conventions remain distinct.

The planner inspects every model–benchmark pair and returns \emph{runnable}, \emph{needs setup}, \emph{blocked}, or \emph{not applicable}. Planning does not load weights or occupy devices, so the full evaluation space is inspected before execution. The planner never degrades a task to fit a model; a protocol mismatch remains not applicable and is not scored as zero.

% \Cref{fig:chapter3-2} shows the current registry: 54 models and 61 benchmark identifiers produce 3,294 pairs, of which 665 share a protocol. The block structure reflects model capabilities: language models reach T1, generation models reach T2 and T3, and policies reach T4.

% \begin{figure}[!htbp]
% \centering
% \includegraphics[width=\linewidth]{figures/ch3-matrix.pdf}
% \caption{Runnable model--benchmark pairs by model protocol family and benchmark category. Counts are obtained by applying the planner to the plugin registry. Empty cells are not applicable. ``Ext.'' denotes benchmarks outside the MassWorld catalog.}
% \label{fig:chapter3-2}
% \end{figure}

Each component owns what only it can determine. Model plugins handle weights, preprocessing, inference, and protocol conversion. Benchmark plugins control data, prompts, ground truth, simulators, judges, and scoring. The core manages discovery, matching, isolation, caching, and recording. This division ensures private answers never reach the model, and judges remain with the benchmark definition, preserving evaluation validity.

\subsection{Execution and Scoring}

\label{sec:execution-and-scoring}

\begin{figure}[!htbp]
\centering
\includegraphics[width=\linewidth]{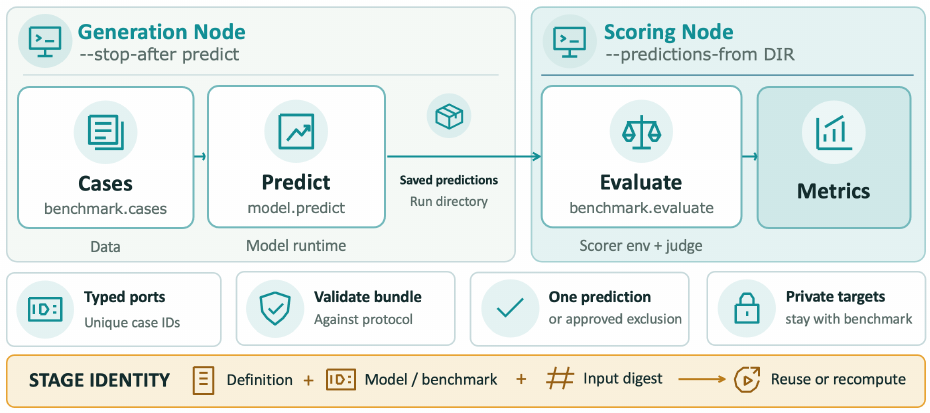}
\caption{Execution stages and validity checks. Stages may run on separate machines: generation nodes stop after prediction, scoring nodes read saved predictions without starting the model. Stage identity governs result reuse.}
\label{fig:chapter3-3}
\end{figure}

An evaluation compiles into stages (\Cref{fig:chapter3-3}). Standard benchmarks use three: the cases stage reads and validates data, the predict stage invokes the model, and the evaluate stage scores predictions against ground truth. Interactive benchmarks replace prediction with rollout, where the benchmark drives the simulator and queries the model at each step.

Each stage declares its environment. Generation requires model dependencies, scoring requires the judge. Because requirements are computed per stage, generation and scoring can be separated through command-line options that split the pipeline across machines.

A saved stage result is reused only when its identity is unchanged. Stage identity combines the stage definition, model and benchmark identities restricted to options affecting that stage, and a content digest of inputs. Option \emph{scope} determines what invalidates: data options invalidate downstream stages, scoring options invalidate only evaluation, and runtime options invalidate nothing. Within a stage, completed samples are matched by case identifier, asynchronous tasks are recovered from receipts, and finished episodes are not repeated. Failed stages are never reused.

A prediction is accepted only after protocol validation. Each selected case requires exactly one prediction or an approved exclusion; otherwise scoring aborts. Coverage—the ratio of scored to selected cases—is reported together with counts of rejected, skipped, and incomplete cases.

Each result states the claims it supports. Subset runs are labeled. Robot benchmarks mark results as reproduction or diagnostic, and all currently indicate that numerical agreement with published leaderboards remains unverified (details in \Cref{app:framework-details}).

\subsection{Result Organization}

\label{sec:result-organization}

Each run produces a directory containing the plan, scorecard, metrics, and evidence. The scorecard records which stages were executed, reused, or failed. The result file contains metrics with per-sample judgements and coverage. Evidence includes the configuration fingerprint, model and benchmark identities, the resolved plan, an append-only event log, and process logs. Inputs and outputs are content-addressed, so each reported value traces to the files that produced it (\Cref{app:framework-details}).

Each benchmark belongs to exactly one task category, determined by its evaluation target rather than the model. Task category, capability dimension, and benchmark are three views of the same scores. WorldAAKit records only the category tag; the mapping to capability dimensions is specified in \Cref{sec:core-capabilities} before results are examined.

The framework does not aggregate scores across benchmarks, since such aggregation would require rankings—e.g., visual plausibility versus manipulation success—that belong to analysis, not measurement. Scores are comparable only when benchmark version, protocol, metric, and denominator coincide. A model profile lists only measured values, stating benchmark, judge, coverage, and claim level for each entry. Non-applicable benchmarks are absent rather than zero, and the coverage of each model bounds the conclusions in \Cref{sec:insight_analysis}.

%% file: sections/04-results-and-findings.tex
% \section{Experimental Results and Key Findings}
% \label{sec:results-and-findings}

\section{Experimental Results and Key Findings}
\label{sec:capability_analysis}
\label{sec:insight_analysis}

This section presents the empirical results from our \mbox{WorldAAKit} evaluation of 20 models across 24 benchmarks, with complete per-benchmark tables and coverage details provided in \Cref{app:complete-results,app:model-coverage}. We first summarize overall task and capability trends (\Cref{sec:macro-coverage-trends}), and then analyze three paradigm-level findings covering emerging embodied capabilities in foundation models (\Cref{sec:foundation-models}), cross-task and long-horizon divergence in robotic manipulation (\Cref{sec:specialized-embodied-models}), and the distinct strengths of video generation models and general world models (\Cref{sec:video-vs-wm}).

\subsection{Overview of Experimental Results}
\label{sec:macro-coverage-trends}

We summarize the experimental results from three complementary perspectives using the benchmark weights in \Cref{app:evaluation-weights}, covering the overall \mbox{WorldAA} Index (\Cref{fig:overview-worldaa-index}), task-category rankings across T1--T4 (\Cref{fig:worldaa-leaderboards}), and capability-level scores across C1--C8 (\Cref{fig:capability-score-heatmap}). Full interactive rankings and detailed benchmark breakdowns are available on the \href{https://worldaa.sii.sh.cn/}{\mbox{WorldAA} leaderboard website}.

\subsubsection{Overall Rankings Across WorldAA Index Views}
\label{sec:overview-worldaa-index}

\begin{figure}[!htbp]
  \centering
  \includegraphics[width=\linewidth]{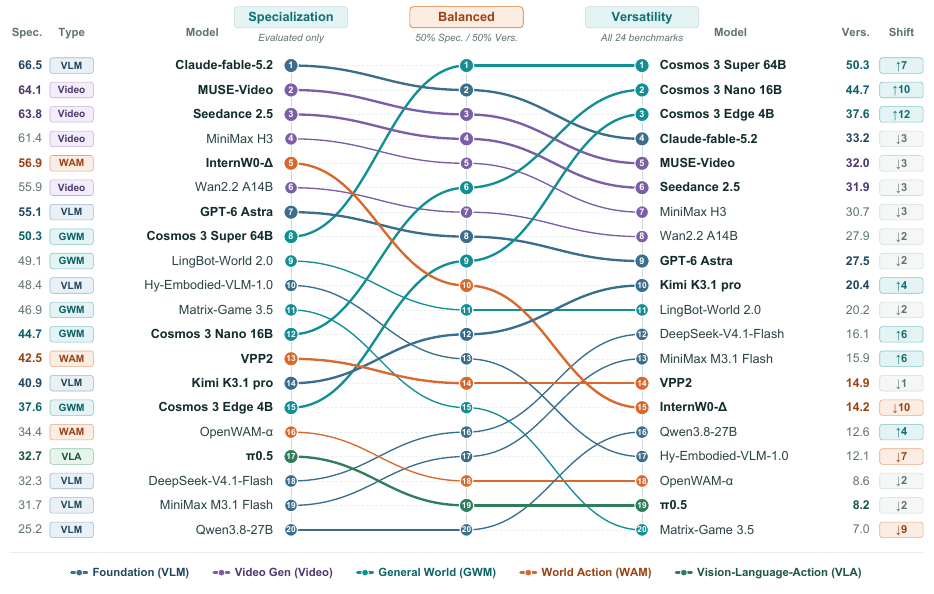}
  \caption{Rank transitions across all 20 evaluated models and five \mbox{WorldAA} paradigms as index emphasis shifts from \emph{Specialization}, the weighted mean over evaluated benchmarks, through \emph{Balanced}, their equal combination, to \emph{Versatility}, the weighted mean across all 24 benchmarks, using the weights in \Cref{app:evaluation-weights}. Left and right columns report exact Specialization and Versatility scores on a 0--100 scale alongside net rank shifts ($\uparrow$/$\downarrow$); complete per-benchmark tables appear in \Cref{app:complete-results}.}
  \label{fig:overview-worldaa-index}
\end{figure}

Task coverage remains sharply segmented by paradigm (\Cref{app:model-coverage}), with the 4B, 16B, and 64B Cosmos~3 variants currently the only model family able to complete all 24 benchmarks across T1--T4. This coverage gap drives large rank shifts across the three \mbox{WorldAA} Index views (\Cref{fig:overview-worldaa-index}). Under \emph{Specialization}, high-scoring models with more limited task coverage hold the top positions, led by Claude-fable-5.2 at 66.5, video generation models including MUSE-Video at 64.1, Seedance~2.5 at 63.8, and MiniMax~H3 at 61.4, and the strongest specialized embodied model, InternW0-$\Delta$, at 56.9. Shifting to \emph{Balanced} and \emph{Versatility} reverses the top of the table. Cosmos~3 Super 64B takes first place under both \emph{Balanced} and \emph{Versatility}, climbing from rank~8 to rank~1 at 50.3 under \emph{Versatility}, while Cosmos~3 Nano 16B rises from rank~12 to rank~2 at 44.7 and Cosmos~3 Edge 4B rises from rank~15 to rank~3 at 37.6. Over the same shift, single-category models drop sharply, with InternW0-$\Delta$ falling ten places and Matrix-Game~3.5 falling nine.

\FloatBarrier

\subsubsection{Task-Category Performance Across T1--T4}
\label{sec:overview-task-categories}

At the task-category level, distinct technical paradigms hold the leading weighted scores across T1--T4 (\Cref{fig:worldaa-leaderboards}). In T1, foundation models sweep the top five positions, led by Claude-fable-5.2 at 70.8, Kimi K3.1 pro at 67.3, and GPT-6 Astra at 67.2, while Cosmos~3 Super 64B stands out among non-foundation models on CLEVRER causal video reasoning. In T2 and T3, video generation models lead the category averages, with MUSE-Video reaching 70.8 on T2 and Seedance~2.5 reaching 58.1 on T3, while general world models including Cosmos~3 Super 64B, LingBot-World~2.0, and Matrix-Game~3.5 lead on specific navigation-control, spatial-consistency, and embodied-motion benchmarks. In T4, frontier foundation models and specialized embodied policies share the top five positions, led by Claude-fable-5.2 at 62.2, InternW0-$\Delta$ at 56.9, VPP2 at 46.5, GPT-6 Astra at 43.0, and OpenWAM-$\alpha$ at 34.4. Within this category, specialized policies remain strongest on standardized and long-horizon robotic execution, while leading foundation models now compete closely on bimanual and diverse manipulation.

\subsubsection{Capability-Level Patterns Across C1--C8}
\label{sec:overview-capabilities}

\begin{figure}[!htbp]
  \centering
  \includegraphics[width=\linewidth]{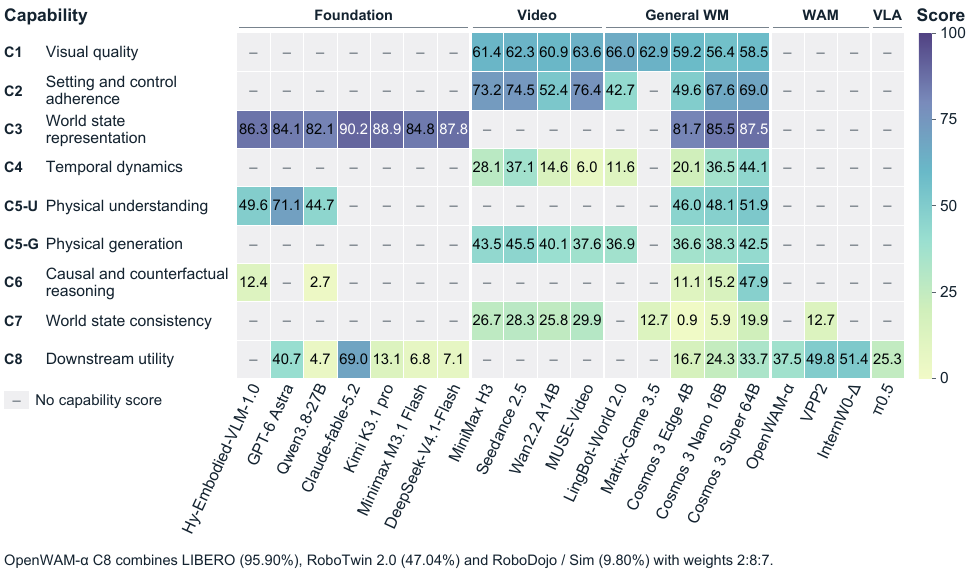}
  \caption{Capability scores for 20 models, grouped by family. Colored cells show scores on a fixed 0--100 scale for model--capability pairs with all designated source metrics available. A gray dash indicates that at least one source metric is missing. C5-U measures physical understanding and C5-G physical generation. Each group uses its benchmarks' relative weights in the overall leaderboard (\Cref{app:capability-mapping}).}
  \label{fig:capability-score-heatmap}
\end{figure}

Capability coverage splits cleanly by technical paradigm (\Cref{fig:capability-score-heatmap} and \Cref{app:capability-mapping}). Foundation models mainly cover C3 world state representation and C8 downstream utility, with partial coverage in C5-U and C6. Video generation models span C1, C2, C4, C5-G, and C7, while specialized embodied policies appear almost exclusively in C8. Only the three Cosmos~3 variants cover all nine capability groups, including both C5-U and C5-G.

Across these dimensions, scores separate clearly between mature skills and persistent bottlenecks. All ten models evaluated on C3 score between 81.7 and 90.2, and C1 and C2 reach up to 66.0 and 76.4. On harder dynamic and physical dimensions, every evaluated model stays below 30.0 on C7, between 36.6 and 45.5 on C5-G, and at most 44.1 on C4. On C8 downstream utility, foundation models show the widest spread within any paradigm, spanning from 4.7 to 69.0. Within the Cosmos~3 family, scaling from 4B to 16B and 64B improves every dimension from C2 through C8 while leaving C1 visual quality nearly flat between 56.4 and 59.2, with the largest gains in C6 causal reasoning from 11.1 to 47.9, C4 temporal dynamics from 20.1 to 44.1, and C7 world state consistency from 0.9 to 19.9.

Taken together, these overall rankings and capability patterns show that cross-task breadth and peak single-category performance have not yet converged in a single paradigm, motivating the paradigm-level analyses that follow.

\subsection{Foundation Models Exhibit Emerging Embodied Capabilities}
\label{sec:foundation-models}

We evaluate six frontier foundation models: GPT-6 Astra, Claude-fable-5.2, Kimi K3.1 pro, Qwen3.8-27B, DeepSeek-V4.1-Flash, and MiniMax M3.1 Flash. We benchmark their embodied performance against general world models (GWMs), vision-language-action models (VLAs), and world action models (WAMs). Our results show that foundation models are now competitive with specialized models on several manipulation tasks, yet their physical execution varies markedly even when their world understanding and planning scores are comparable. We further examine which dimensions of world understanding align most closely with downstream embodied performance.

\subsubsection{Foundation Models Approach Specialized Models on Bimanual and Diverse Manipulation but Lag on Standardized Tasks}
\label{sec:foundation-manipulation}

\begin{figure*}[!t]
    \centering
    \includegraphics[width=0.78\textwidth]{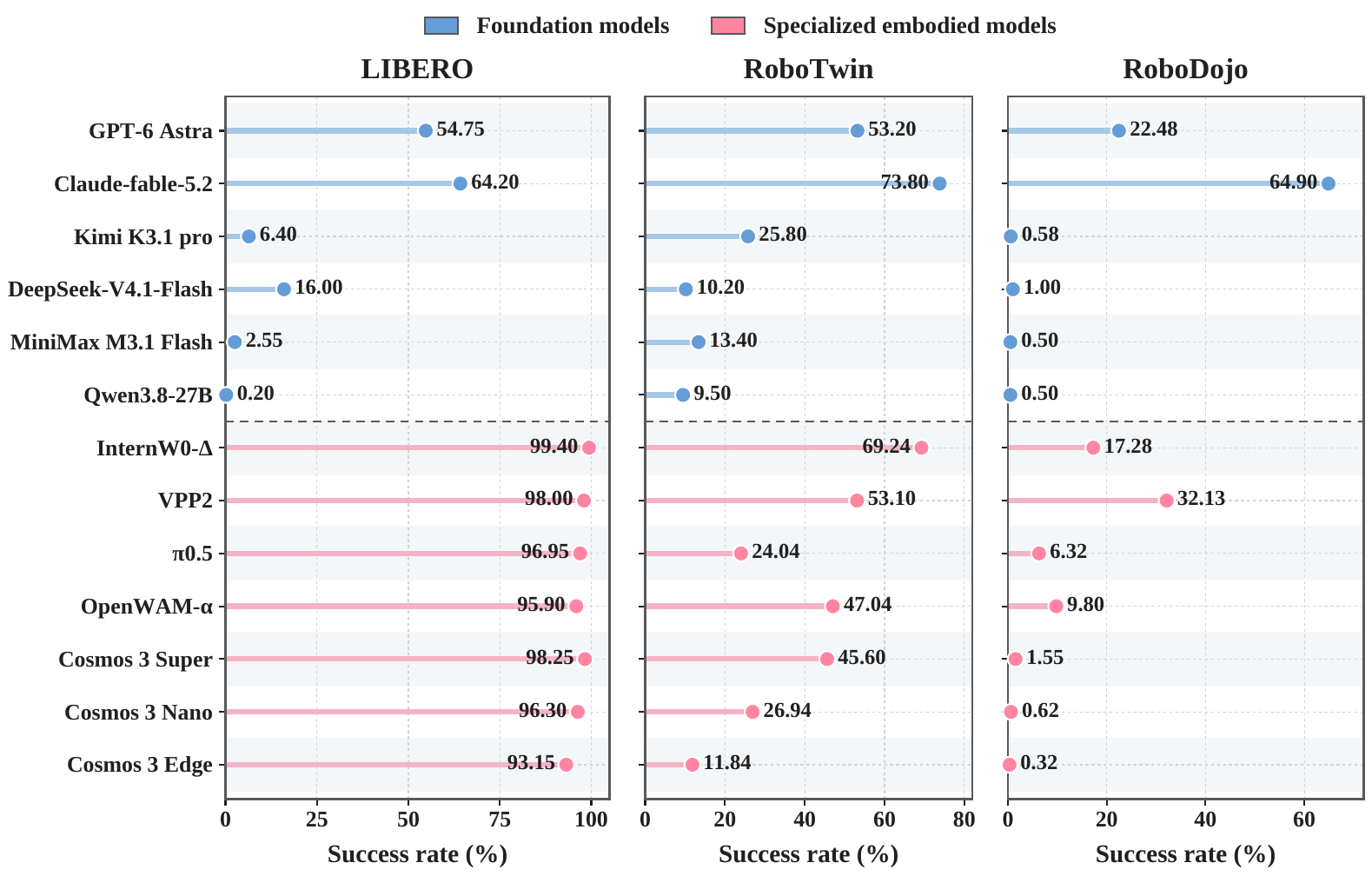}
    \caption{
        Comparison of manipulation performance for foundation models (blue) and specialized embodied models (pink) across LIBERO, RoboTwin, and RoboDojo.
    }
    \label{fig:foundation-manipulation}
\end{figure*}

Figure~\ref{fig:foundation-manipulation} compares the manipulation performance of six foundation models and seven specialized embodied models across LIBERO, RoboTwin 2.0 (hereafter RoboTwin), and RoboDojo. We have the following observations:

\begin{itemize}[leftmargin=*]

    \item \textbf{Foundation models achieve competitive performance with specialized models on bimanual and diverse manipulation tasks.}

    On RoboTwin, Claude-fable-5.2 reaches a 73.80\% success rate, exceeding all seven specialized model variants in our comparison, including InternW0-$\Delta$ (69.24\%), the strongest specialized model, by 4.56 percentage points. GPT-6 Astra attains 53.20\%, closely matching VPP2 (53.10\%) and outperforming OpenWAM-$\alpha$ (47.04\%). On RoboDojo, GPT-6 Astra achieves an average success rate of 22.48\%, exceeding InternW0-$\Delta$ (17.28\%) and $\pi$0.5 (6.32\%), while VPP2 achieves a higher success rate of 32.13\%. These results show that leading foundation models can match or exceed specialized embodied models on some manipulation tasks.

    \item \textbf{Specialized models retain a substantial advantage on standardized manipulation.}

    On LIBERO, all seven specialized variants achieve success rates between 93.15\% and 99.40\%, whereas the six foundation models span a much lower and wider range from 0.20\% to 64.20\%. This contrast with RoboTwin and RoboDojo highlights that foundation models demonstrate competitive performance across diverse and bimanual manipulation settings, while specialized models remain substantially stronger on standardized manipulation suites.

\end{itemize}

\FloatBarrier

\subsubsection{Foundation Models with Similar Understanding and Planning Can Differ Sharply in Physical Execution}
\label{sec:foundation-execution-gap}

\begin{figure*}[!t]
    \centering
    \begin{subfigure}[t]{0.48\textwidth}
        \vspace{0pt}
        \centering
        \includegraphics[width=\linewidth]{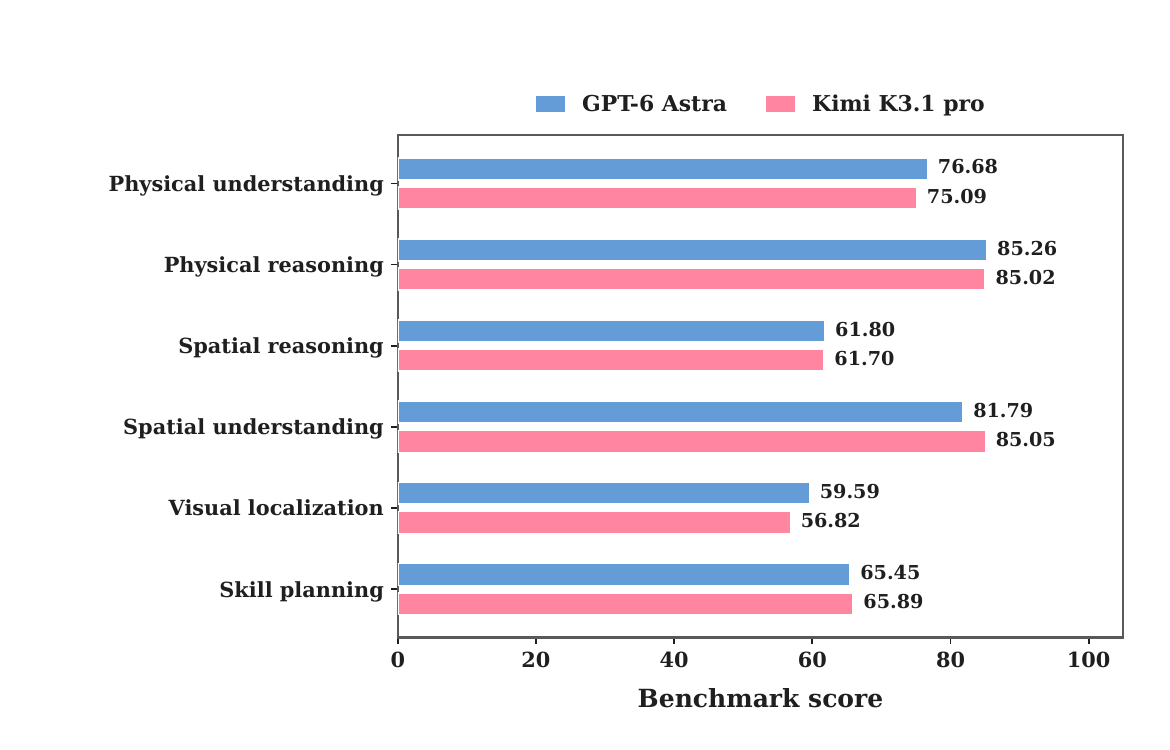}
        \caption{World understanding and skill planning.}
        \label{fig:gpt-kimi-understanding}
    \end{subfigure}
    \hfill
    \begin{subfigure}[t]{0.48\textwidth}
        \vspace{0pt}
        \centering
        \includegraphics[width=\linewidth]{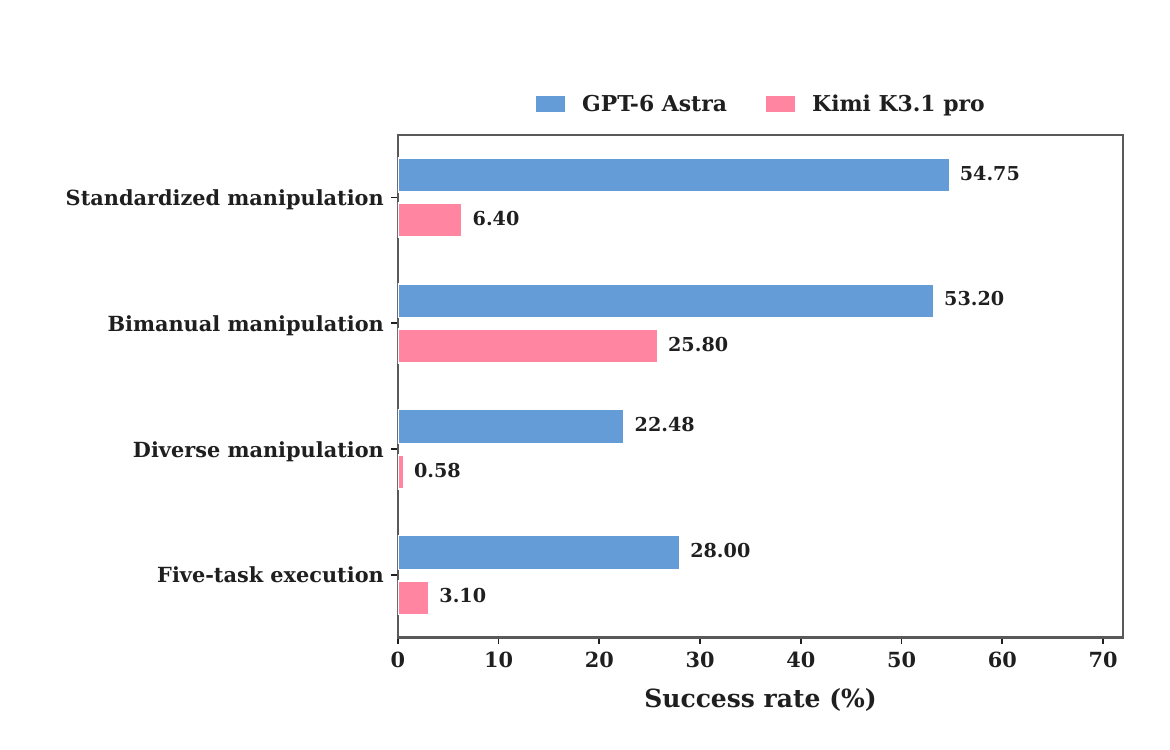}
        \caption{Embodied execution.}
        \label{fig:gpt-kimi-execution}
    \end{subfigure}
    \caption{
        Comparison of GPT-6 Astra and Kimi K3.1 pro across world understanding, skill planning, and embodied execution.
    }
    \label{fig:understanding-execution}
\end{figure*}

\begin{figure}[!htbp]
    \centering
    \includegraphics[width=0.78\linewidth]{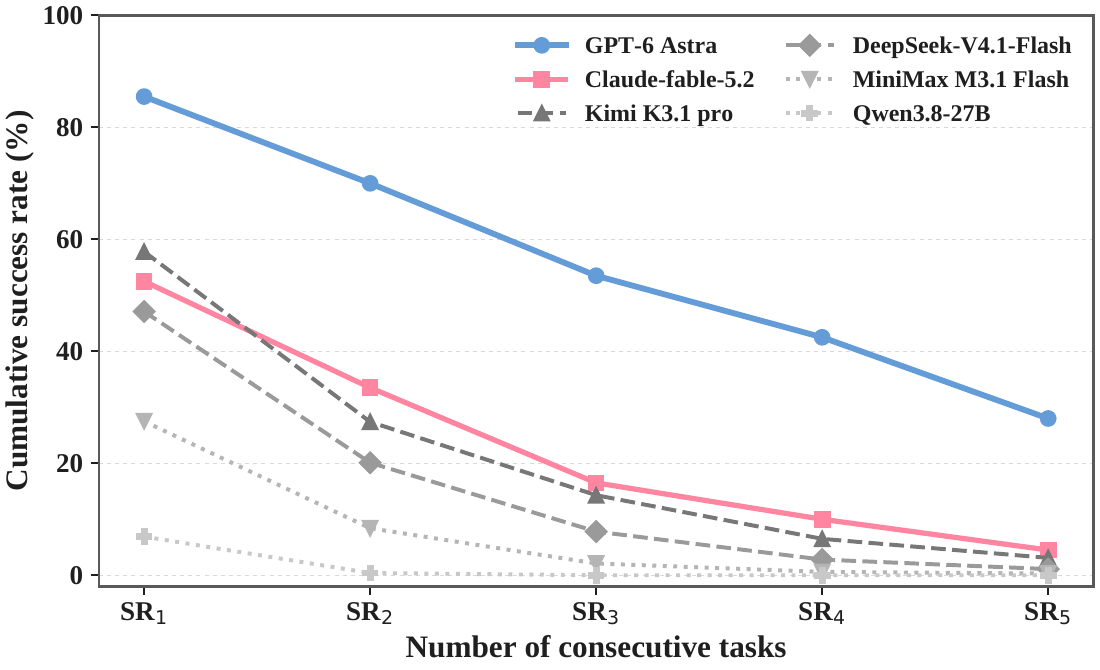}
    \caption{
        Cumulative success rates of six foundation models as the number of consecutive CALVIN tasks increases. SR$_k$ denotes the success rate of completing the first $k$ consecutive language-conditioned tasks.
    }
    \label{fig:foundation-calvin}
\end{figure}

Table~\ref{tab:gpt-kimi-capability} and Figure~\ref{fig:understanding-execution} compare world understanding, skill planning, and embodied execution between GPT-6 Astra and Kimi K3.1 pro. Figure~\ref{fig:foundation-calvin} presents the CALVIN long-horizon results across all six foundation models. On CALVIN, SR$_k$ denotes the success rate for completing the first $k$ consecutive language-conditioned tasks in an evaluation sequence; thus, SR$_1$ measures single-task success, whereas SR$_5$ requires completing all five consecutive tasks. We observe the following patterns:

\begin{itemize}[leftmargin=*]

    \item \textbf{Foundation models with comparable understanding and planning scores exhibit large differences in physical execution.}

    GPT-6 Astra and Kimi K3.1 pro achieve nearly identical scores on PhysBench (76.68 vs.\ 75.09), CLEVRER (85.26 vs.\ 85.02), and MMSI-Bench (61.80 vs.\ 61.70), and perform comparably on structured skill sequence planning in VLABench (65.45 vs.\ 65.89). Despite these similarities, their embodied execution differs substantially: GPT-6 Astra outperforms Kimi K3.1 pro by 48.35 percentage points on LIBERO, 27.40 points on RoboTwin, and 21.90 points on RoboDojo, and attains a 28.0\% five-task success rate on CALVIN (SR$_5$) compared to Kimi K3.1 pro's 3.1\%. This gap is not isolated to a single pair: Claude-fable-5.2 and Kimi K3.1 pro also score closely on visual and spatial benchmarks such as CV-Bench (92.27 vs.\ 90.81) and EmbSpatial-Bench (86.10 vs.\ 85.05), yet Claude-fable-5.2 leads by 57.80 percentage points on LIBERO and 48.00 points on RoboTwin.

   \item \textbf{Foundation models differ substantially in their ability to sustain execution over long task horizons.}

    As shown in Figure~\ref{fig:foundation-calvin}, foundation models exhibit markedly different rates of performance degradation as the task horizon increases. GPT-6 Astra retains 32.75\% of its initial success rate from SR$_1$ to SR$_5$, compared with 8.57\% for Claude-fable-5.2 and 5.36\% for Kimi K3.1 pro. Notably, Claude-fable-5.2 and Kimi K3.1 pro achieve single-task success rates above 50\%, yet neither exceeds 5\% when executing five consecutive tasks. These results reveal substantial differences in the ability of foundation models to sustain successful execution over extended task sequences.

\end{itemize}

\begin{table*}[!t]
    \centering
    \caption{
        World understanding, skill planning, and embodied execution of GPT-6 Astra and Kimi K3.1 pro. $\Delta$ denotes raw score differences for understanding and planning benchmarks and percentage-point (pp) differences for execution success rates. CALVIN SR$_k$ denotes the success rate of completing $k$ consecutive tasks.
    }
    \label{tab:gpt-kimi-capability}
    \footnotesize
    \setlength{\tabcolsep}{4pt}
    \renewcommand{\arraystretch}{1.0}
    \begin{tabular}{llrrr}
        \toprule
        Capability & Benchmark & GPT-6 Astra & Kimi K3.1 pro & $\Delta$ \\
        \midrule
        \multicolumn{5}{l}{\textbf{\textsc{World Understanding}}} \\
        \addlinespace[2pt]
        Physical understanding & PhysBench & 76.68 & 75.09 & +1.59 \\
        Physical reasoning & CLEVRER & 85.26 & 85.02 & +0.24 \\
        Spatial reasoning & MMSI-Bench & 61.80 & 61.70 & +0.10 \\
        Spatial understanding & EmbSpatial-Bench & 81.79 & 85.05 & $-$3.26 \\
        Visual localization & PIO & 59.59 & 56.82 & +2.77 \\
        \addlinespace[3pt]
        \midrule
        \multicolumn{5}{l}{\textbf{\textsc{Skill Planning}}} \\
        \addlinespace[2pt]
        Skill sequence planning & VLABench & 65.45 & 65.89 & $-$0.44 \\
        \addlinespace[3pt]
        \midrule
        \multicolumn{5}{l}{\textbf{\textsc{Embodied Execution}}} \\
        \addlinespace[2pt]
        Standardized manipulation & LIBERO & 54.75\% & 6.40\% & +48.35 pp \\
        Bimanual manipulation & RoboTwin & 53.20\% & 25.80\% & +27.40 pp \\
        Diverse manipulation & RoboDojo & 22.48\% & 0.58\% & +21.90 pp \\
        Five-task execution & CALVIN SR$_5$ & 28.00\% & 3.10\% & +24.90 pp \\
        \bottomrule
    \end{tabular}
\end{table*}

\FloatBarrier

\subsubsection{Foundation Models with Stronger Video, Physical, and Spatial Understanding Tend to Rank Higher on Embodied Tasks}
\label{sec:foundation-understanding-alignment}

\begin{figure*}[!t]
    \centering
    \includegraphics[width=0.88\textwidth]{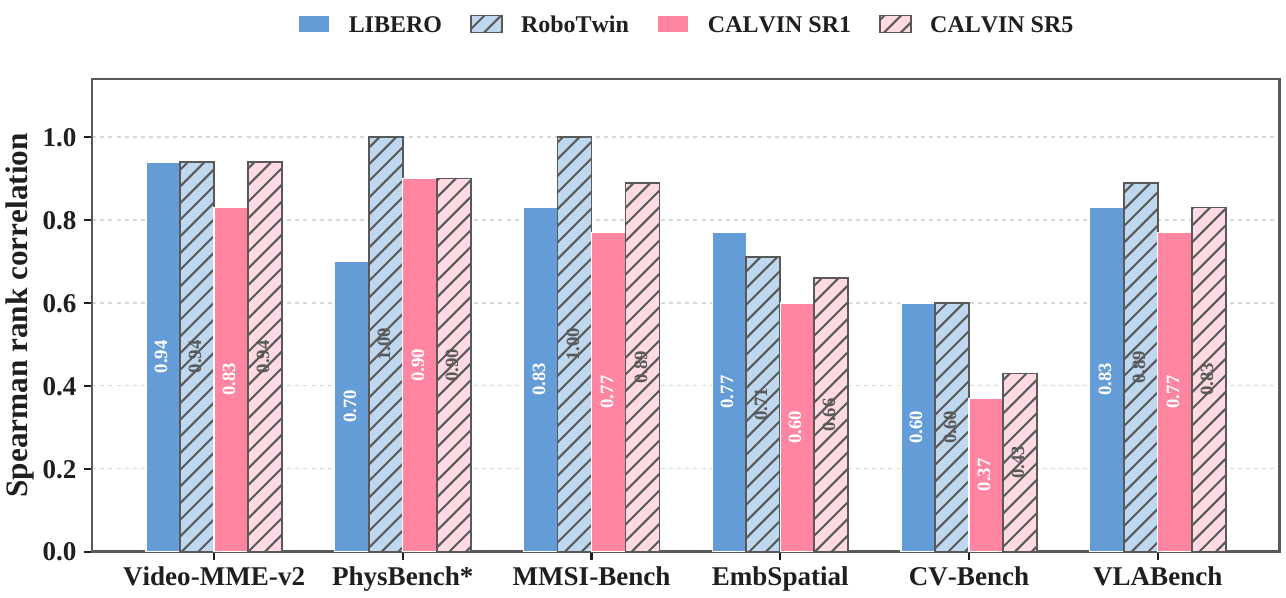}
    \caption{
        Spearman rank correlations ($\rho$) between world understanding, skill planning, and embodied execution across the six foundation models. Higher values indicate stronger rank-order agreement.
    }
    \label{fig:understanding-correlations}
\end{figure*}

While pairwise comparisons show that comparable understanding does not guarantee equal execution performance, a broader cross-model analysis reveals clear rank-order trends. Table~\ref{tab:foundation-rank-correlation} and Figure~\ref{fig:understanding-correlations} report the Spearman rank correlations ($\rho$) between world understanding, skill planning, and four embodied execution metrics across the six foundation models. We have the following observations:

\begin{itemize}[leftmargin=*]

    \item \textbf{Video, physical, and spatial understanding show strong rank alignment with embodied execution performance.}

    Video-MME-v2 exhibits consistently high correlations across all four execution metrics ($\rho = 0.94$ on LIBERO, $0.94$ on RoboTwin, $0.83$ on CALVIN SR$_1$, and $0.94$ on CALVIN SR$_5$). PhysBench shows a comparable trend ($\rho = 0.77$, $0.94$, $0.89$, and $0.94$), while MMSI-Bench reaches $\rho = 1.00$ on RoboTwin and $0.89$ on CALVIN SR$_5$. These patterns indicate that foundation models with stronger dynamic video comprehension, physical reasoning, and spatial reasoning tend to rank higher on embodied execution.

    \item \textbf{Basic visual understanding shows weaker rank alignment, whereas skill planning remains strongly associated with embodied performance.}

    By contrast, CV-Bench correlates more weakly with execution ($\rho = 0.60$ on LIBERO and RoboTwin, $0.37$ on CALVIN SR$_1$, and $0.43$ on CALVIN SR$_5$). Structured skill planning on VLABench maintains substantially stronger alignment across the same metrics ($\rho = 0.83$, $0.89$, $0.77$, and $0.83$). This contrast suggests that embodied performance is more closely associated with complex world understanding and structured planning than with basic visual perception alone.

\end{itemize}

\begin{table*}[!t]
    \centering
    \caption{
        Spearman rank correlations ($\rho$) between world understanding, skill planning, and embodied execution across the six foundation models.
    }
    \label{tab:foundation-rank-correlation}
    \footnotesize
    \setlength{\tabcolsep}{4pt}
    \renewcommand{\arraystretch}{1.0}
    \begin{tabular}{lrrrr}
        \toprule
        Benchmark & LIBERO & RoboTwin & CALVIN SR$_1$ & CALVIN SR$_5$ \\
        \midrule
        \multicolumn{5}{l}{\textbf{\textsc{World Understanding}}} \\
        \addlinespace[2pt]
        Video-MME-v2 & 0.94 & 0.94 & 0.83 & 0.94 \\
        PhysBench & 0.77 & 0.94 & 0.89 & 0.94 \\
        CLEVRER & 0.66 & 0.94 & 0.66 & 0.77 \\
        CV-Bench & 0.60 & 0.60 & 0.37 & 0.43 \\
        EmbSpatial-Bench & 0.77 & 0.71 & 0.60 & 0.66 \\
        PIO & 0.60 & 0.83 & 0.60 & 0.71 \\
        MMSI-Bench & 0.83 & 1.00 & 0.77 & 0.89 \\
        VSI-Bench & 0.66 & 0.77 & 0.83 & 0.77 \\
        \addlinespace[3pt]
        \midrule
        \multicolumn{5}{l}{\textbf{\textsc{Skill Planning}}} \\
        \addlinespace[2pt]
        VLABench & 0.83 & 0.89 & 0.77 & 0.83 \\
        \bottomrule
    \end{tabular}
\end{table*}

\FloatBarrier

\subsection{Cross-Task and Long-Horizon Divergence in Robotic Manipulation}
\label{sec:specialized-embodied-models}

Beyond the comparison with foundation models, models trained or adapted for robotic control, including world action models (WAMs), vision-language-action models (VLAs), and action-adapted general world models (GWMs), perform very differently across manipulation benchmarks. While several of these models now approach saturation on standardized manipulation tasks, their rankings change substantially under bimanual coordination, environmental randomization, diverse manipulation, and long-horizon execution.

\subsubsection{Rankings Diverge Across Standardized, Bimanual, and Diverse Tasks}
\label{sec:specialized-manipulation-divergence}

On the standardized manipulation benchmark LIBERO, scores across the evaluated WAM, VLA, and action-adapted GWM models cluster near the top, with InternW0-$\Delta$, Cosmos~3 Super, VPP2, and $\pi$0.5 achieving 99.40\%, 98.25\%, 98.00\%, and 96.95\%, respectively (\Cref{tab:app-t4}). At this level, aggregate LIBERO success rates make it difficult to distinguish among strong robotic control models.

Performance differences become much clearer on benchmarks that involve bimanual coordination, domain randomization, and diverse manipulation tasks. On RoboTwin~2.0, InternW0-$\Delta$ leads this group at 69.24\%, ahead of VPP2 at 53.10\%, Cosmos~3 Super at 45.60\%, and $\pi$0.5 at 24.04\%. On RoboDojo, which spans generalization, memory, precision manipulation, long-horizon, and open tasks, the ranking shifts again, with VPP2 achieving the highest directly comparable average success rate at 32.13\%, followed by InternW0-$\Delta$ at 17.28\%, $\pi$0.5 at 6.32\%, and Cosmos~3 Super at 1.55\%.

\begin{figure}[!htbp]
  \centering
  \includegraphics[width=\linewidth]{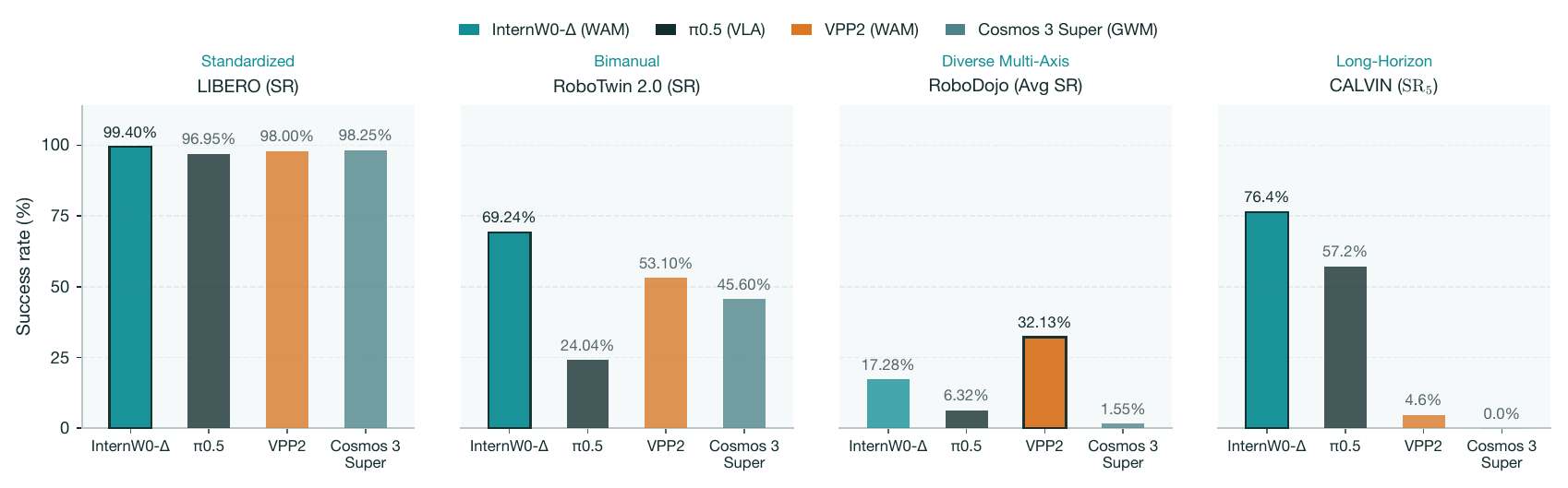}
  \caption{Cross-task divergence across four representative WAM, VLA, and action-adapted GWM models on LIBERO, RoboTwin~2.0, RoboDojo, and CALVIN SR$_5$. All panels share a common 0--100\% vertical scale; outlined bars denote the panel leader.}
  \label{fig:specialized-divergence}
\end{figure}

Comparing individual models across benchmarks highlights how large these gaps can be (\Cref{fig:specialized-divergence}). VPP2 and $\pi$0.5 differ by roughly 1 percentage point on LIBERO, yet are separated by over 29 percentage points on RoboTwin~2.0 and nearly 26 percentage points on RoboDojo. Similarly, Cosmos~3 Super reaches 98.25\% on LIBERO but achieves only 1.55\% on RoboDojo. As a result, a single benchmark score cannot summarize robotic manipulation performance, since standardized tasks, bimanual coordination, environmental generalization, and precision manipulation place distinct demands on a model.

\subsubsection{Long-Horizon Success Decays at Sharply Different Rates}
\label{sec:specialized-long-horizon}

\begin{figure}[!htbp]
  \centering
  \includegraphics[width=\linewidth]{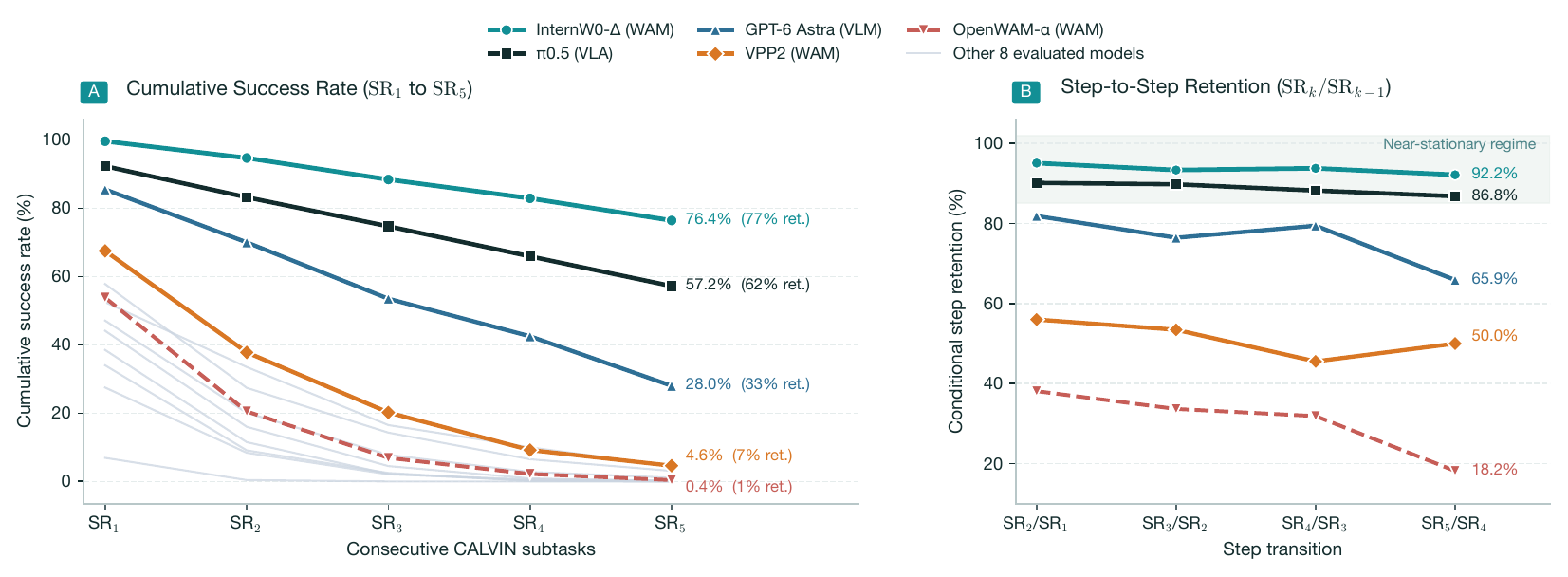}
  \caption{Long-horizon execution on CALVIN across all 13 evaluated models. Panel~A plots cumulative success rates (SR$_1$ to SR$_5$), highlighting five representative models alongside the remaining eight in light gray. Panel~B plots conditional step-to-step retention ($\text{SR}_k/\text{SR}_{k-1}$), separating near-stationary models from rapidly decaying ones.}
  \label{fig:calvin-horizon}
\end{figure}

Long-horizon task chains widen reliability differences that single-task benchmarks obscure. On CALVIN, cumulative success rates SR$_1$--SR$_5$ track completion across one to five consecutive subtasks, highlighting how well a model sustains execution over extended horizons (\Cref{fig:calvin-horizon} and \Cref{tab:calvin-long-horizon}).

InternW0-$\Delta$ starts at 99.6\% on SR$_1$ and retains 76.4\% through five consecutive tasks, corresponding to an SR$_5$/SR$_1$ retention ratio of 76.7\%, while $\pi$0.5 moves from 92.3\% to 57.2\% with 62.0\% retention. VPP2, which leads on RoboDojo, drops sharply from 67.5\% on SR$_1$ to 4.6\% on SR$_5$ at 6.8\% retention, and OpenWAM-$\alpha$ falls from 53.8\% to 0.4\% at 0.7\% retention.

Step-to-step conditional retention ($\text{SR}_k / \text{SR}_{k-1}$) sharpens this difference (\Cref{fig:calvin-horizon}, Panel~B). Across steps two through five, InternW0-$\Delta$ and $\pi$0.5 maintain nearly stationary per-step retention at 92.2\%--95.1\% and 86.8\%--90.1\%, respectively. VPP2 retains only 45.5\%--56.0\% per additional subtask, and OpenWAM-$\alpha$ declines progressively from 38.1\% to 18.2\%. A similar horizon amplification appears in foundation models. GPT-6 Astra trails $\pi$0.5 by only 6.8 percentage points at SR$_1$, at 85.5\% versus 92.3\%, but the gap widens to 29.2 percentage points by SR$_5$, at 28.0\% versus 57.2\%.

\begin{table}[!htbp]
  \centering
  \small
  \caption{Cumulative long-horizon success rates and retention ratios on CALVIN.}
  \label{tab:calvin-long-horizon}
  \begin{tabularx}{\linewidth}{@{}Y r r r r@{}}
    \toprule
    \textbf{Model} & \textbf{SR$_1$} & \textbf{SR$_5$} & \textbf{SR$_5$/SR$_1$} & \textbf{Step Retention ($\text{SR}_k/\text{SR}_{k-1}$)} \\
    \midrule
    InternW0-$\Delta$ & 99.6\% & 76.4\% & 76.7\% & 92.2\%--95.1\% \\
    $\pi$0.5 & 92.3\% & 57.2\% & 62.0\% & 86.8\%--90.1\% \\
    GPT-6 Astra & 85.5\% & 28.0\% & 32.7\% & 65.9\%--81.9\% \\
    VPP2 & 67.5\% & 4.6\% & 6.8\% & 45.5\%--56.0\% \\
    OpenWAM-$\alpha$ & 53.8\% & 0.4\% & 0.7\% & 18.2\%--38.1\% \\
    \bottomrule
  \end{tabularx}
  \tablenote{Step retention reports the min--max range of $\text{SR}_k/\text{SR}_{k-1}$ for $k \in \{2,3,4,5\}$.}
\end{table}

\subsection{Video Generation Models and General World Models}
\label{sec:video-vs-wm}

Evaluation of video generation models has expanded beyond perceptual quality into world-modeling tasks including state evolution, robotic-video instruction following, and multi-turn interaction. Across T3 benchmarks, video generation models and general world models show distinct strengths across different interactive and physical tasks.

\subsubsection{Video Models Lead in Generation, While General World Models Lead in Control}
\label{sec:video-wm-t3}

On STEVO-Bench, which tests whether world states continue to evolve coherently when objects are occluded, darkened, or leave the camera view, video generation models occupy all top four positions (\Cref{tab:app-t3}). MUSE-Video reaches 28.51\%, ahead of Seedance~2.5 at 27.60\%, MiniMax~H3 at 26.24\%, and Wan2.2~A14B at 25.34\%, and well above the top general world model, Cosmos~3 Super~64B, at 18.55\%. Even the highest score remains below 30\%, underscoring the difficulty of maintaining unobserved state evolution.

\begin{figure}[!htbp]
  \centering
  \includegraphics[width=\linewidth]{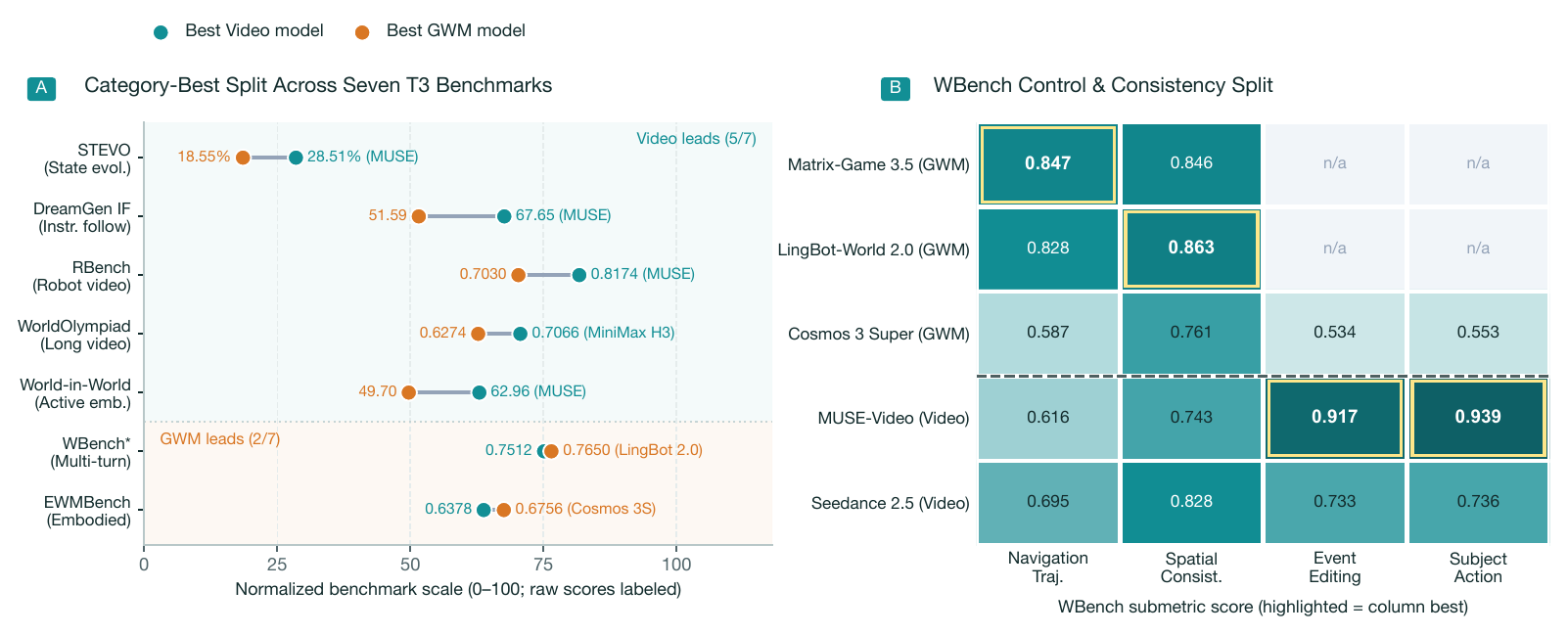}
  \caption{Distinct strengths of video generation (Video) and general world model (GWM) families across T3 benchmarks. Panel~A compares category-best scores across all seven T3 benchmarks on a shared 0--100 normalized scale, with raw scores and leading models labeled; complete tables appear in \Cref{tab:app-t3}. On WBench\textsuperscript{*}, interaction scores for LingBot-World~2.0 and Matrix-Game~3.5 cover navigation trajectories only. Panel~B breaks down WBench into navigation trajectory, spatial consistency, event editing, and subject action adherence, showing the split between navigation-oriented general world models and semantic video generation models.}
  \label{fig:video-wm-t3}
\end{figure}

Video generation models also lead on robotic-video instruction following, long-video synthesis, and active embodied tasks. On DreamGen Bench Instruction Following (IF), MUSE-Video at 67.65 and Seedance~2.5 at 65.08 surpass Cosmos~3 Super~64B at 51.59. On RBench, MUSE-Video at 0.8174 and Seedance~2.5 at 0.7844 exceed Cosmos~3 Super~64B at 0.7030. On WorldOlympiad, MiniMax~H3 achieves 0.7066 overall versus 0.6274 for Cosmos~3 Super~64B, and on World-in-World, MUSE-Video leads at 62.96 versus 49.70 for Cosmos~3 Super~64B. Across all seven T3 benchmarks, video generation models hold the highest category score on five (\Cref{fig:video-wm-t3} and \Cref{tab:app-t3}).

Relative strengths shift on multi-turn navigation control, spatial consistency, and embodied motion accuracy. On WBench multi-turn interaction, LingBot-World~2.0 achieves the highest overall score at 0.7650, narrowly ahead of MUSE-Video at 0.7512 and Seedance~2.5 at 0.7409. Breaking down the WBench interaction submetrics shows a clear split (\Cref{fig:video-wm-t3}, Panel~B, and \Cref{app:t3-submetrics}). Matrix-Game~3.5 at 0.8472 and LingBot-World~2.0 at 0.8282 lead strongly on navigation trajectory control and reach 0.8459--0.8633 on spatial--geometric consistency, surpassing video models on navigation, where Seedance~2.5 is highest at 0.6952. On semantic event editing and subject action adherence, MUSE-Video reaches 0.9168 and 0.9392, substantially outperforming Cosmos~3 Super~64B at 0.5344 and 0.5532. On EWMBench, which focuses on embodied scenes and motion, Cosmos~3 Super~64B achieves the highest overall score at 0.6756, ahead of Seedance~2.5 at 0.6378, and ranks first among all eight evaluated models on Motion at 0.4406.

Rank correlations across T2 and T3 confirm this split. Across the eight model variants evaluated on both T2 and T3 benchmarks, WorldModelBench I2V aligns closely with STEVO at Spearman $\rho = 0.976$ and with RBench at $\rho = 0.952$, while showing a negative correlation with EWMBench Overall at $\rho = -0.310$. MUSE-Video illustrates this divide directly, ranking first on STEVO at 28.51\%, DreamGen IF at 67.65, and RBench at 0.8174, while finishing last among all eight evaluated models on EWMBench Overall at 0.4779.

\subsubsection{Visual Stability Outpaces Physical Dynamics and Motion Accuracy}
\label{sec:visual-stability-vs-physics}

Granular metrics across WBench and EWMBench show that visual smoothness and temporal stability are largely mature, while physically grounded dynamics and embodied motion accuracy lag substantially (\Cref{app:t3-submetrics}).

Across the nine evaluated model variants on WBench, Motion Smoothness ranges from 0.9649 to 0.9878 and Temporal Flickering from 0.9146 to 0.9598, while the Physical aggregate spans only 0.3790 to 0.6420. Across the eight evaluated models on EWMBench, Scene Consistency reaches 0.6750 to 0.9019, while the aggregated Motion score, combining HSD, nDTW, and Dynamics, ranges only from 0.0603 to 0.4406.

\begin{figure}[!htbp]
  \centering
  \includegraphics[width=\linewidth]{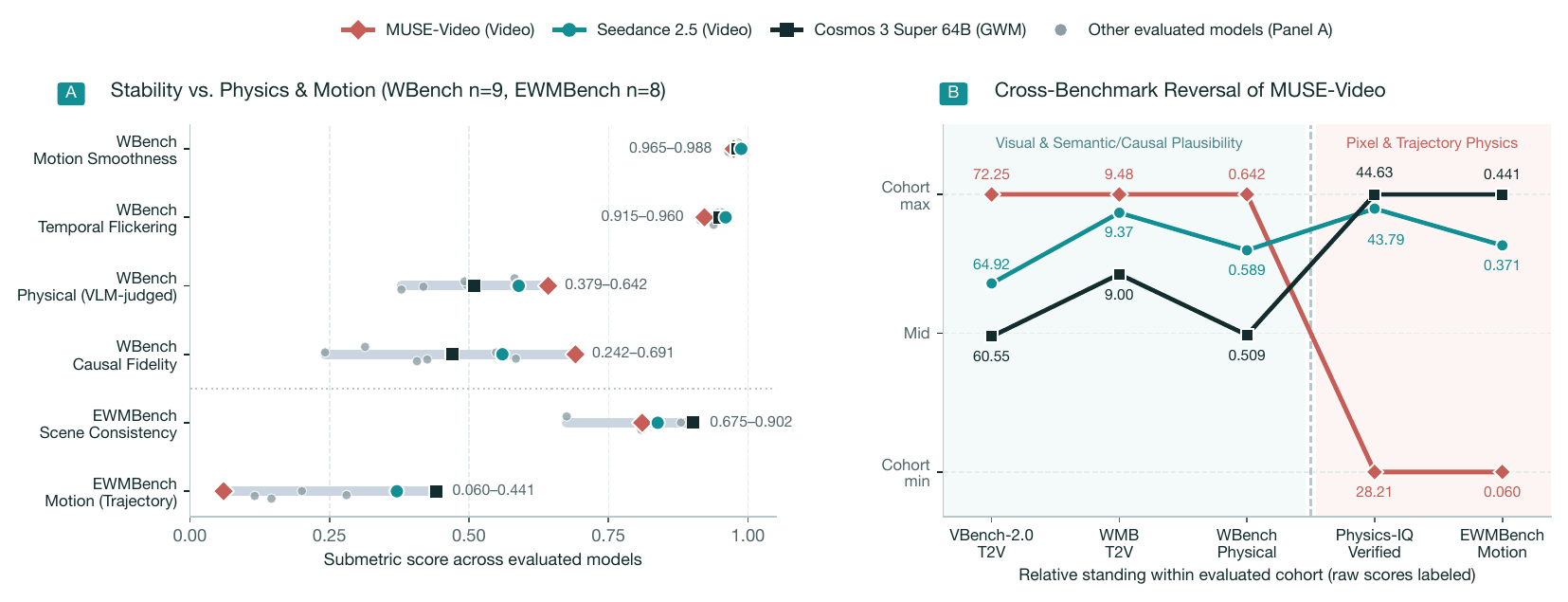}
  \caption{Visual stability versus physically grounded dynamics across WBench and EWMBench. Panel~A shows score distributions across 9 evaluated models on WBench and 8 on EWMBench, highlighting MUSE-Video, Seedance~2.5, and Cosmos~3 Super~64B. Panel~B plots relative standing within the evaluated cohort across five benchmarks, illustrating the reversal of MUSE-Video between visual or semantic plausibility and pixel- or trajectory-level physical accuracy.}
  \label{fig:stability-vs-physics}
\end{figure}

MUSE-Video shows a clear reversal across benchmarks (\Cref{fig:stability-vs-physics}). It leads on VBench-2.0 T2V at 72.25, WorldModelBench T2V at 9.48, and WBench's VLM-judged Physical and Causal Fidelity metrics at 0.6420 and 0.6907, but ranks last among all evaluated models on Physics-IQ Verified at 28.21, compared with 43.79 for Seedance~2.5 and 44.63 for Cosmos~3 Super~64B, as well as on EWMBench Motion at 0.0603.

These results show that smooth, visually convincing video does not guarantee physically accurate dynamics. Even across physics benchmarks, VLM-judged semantic plausibility can diverge sharply from pixel- and trajectory-level accuracy. High-fidelity visual synthesis provides a strong foundation for world simulation, but for robotic data synthesis, interactive simulation, and downstream control, closing the gap in state evolution, multi-turn interaction, physical faithfulness, and motion accuracy remains decisive.

%% file: sections/05-implications-and-directions.tex
\section{Discussion and Future Directions}
\label{sec:implications-and-directions}

The empirical findings in \Cref{sec:capability_analysis} point to two central directions shaping the next stage of world modeling. First, foundation models are rapidly expanding into tasks traditionally handled by dedicated world models and embodied policies, raising important questions about unified architectures, self-improvement, and inference efficiency. Second, practical deployment in physical and interactive environments demands capabilities that go well beyond basic visual understanding, temporal smoothness, and standardized single-task manipulation, calling for focused progress on physical dynamics, causal reasoning, long-horizon reliability, and more realistic evaluation protocols.

\subsection{Opportunities and Challenges for Foundation Models}
\label{sec:future-foundation-models}

Foundation models are increasingly disrupting traditional paradigms in world modeling. As shown in \Cref{sec:foundation-models}, leading foundation models already achieve strong world understanding, reaching up to 92.3\% on CV-Bench and 76.7\% on PhysBench, and match or surpass dedicated robotic policies on selected manipulation benchmarks. On RoboTwin~2.0, Claude-fable-5.2 reaches 73.8\%, ahead of the strongest WAM, InternW0-$\Delta$, at 69.2\%, while on RoboDojo, GPT-6 Astra reaches 22.5\% average success rate, ahead of InternW0-$\Delta$ at 17.3\% and behind VPP2 at 32.1\%. Beyond benchmark execution, recent work shows that foundation models can construct interactive and editable 3D environments by invoking external and programmatic tools~\citep{yang2024holodeck,hu2024scenecraft}, entering territory traditionally associated with dedicated world models. Together with efforts to unify world simulation and robotic control~\citep{agarwal2025cosmos,ye2026worldaction}, these trends reflect a broader convergence across understanding, prediction, generation, and action. Because foundation models are pretrained on massive text, image, and video corpora, they already encode broad priors over physical scenes, objects, and interactions. Bringing world modeling and control closer within unified frameworks offers a path to leverage these shared priors across tasks and modalities.

Recent gains in reasoning models through recursive self-improvement (RSI), where models iteratively refine their behavior from verifiable feedback~\citep{zelikman2022star,guo2025deepseekr1,zhao2025absolutezero}, raise the question of whether a similar loop can accelerate world modeling. Static pretraining corpora and fixed demonstrations cannot easily capture every consequence of physical interaction, whereas repeated interaction with simulated or physical environments directly exposes discrepancies between predicted states and observed outcomes. Using these prediction and execution errors as verifiable training signals could iteratively strengthen dynamics modeling, action-conditioned state transitions, and task planning, while stronger world modeling can in turn improve exploration and policy learning.

Deploying foundation models as world models still faces two major practical obstacles. First, clear capability gaps remain in physical execution (\Cref{sec:foundation-models}). On standardized LIBERO manipulation, evaluated foundation models span 0.2\%--64.2\%, well below the 93.2\%--99.4\% achieved by the WAM, VLA, and GWM models. On five-step CALVIN SR$_5$ chains, the strongest foundation model, GPT-6 Astra at 28.0\%, trails InternW0-$\Delta$ at 76.4\% and $\pi$0.5 at 57.2\% by wide margins. Moreover, foundation models with nearly identical understanding and planning scores can still differ by more than 48 percentage points in manipulation success, showing that upstream reasoning does not automatically translate into reliable low-level control. Second, inference latency remains a major barrier to real-world deployment. Running a large foundation model at every control step is too slow for high-frequency closed-loop robotic execution, and latency constraints are even tighter when a model must act continuously as a real-time interactive simulator. Following the distinction between System~2 and System~1~\citep{kahneman2011thinking}, foundation models behave more like System~2, supporting broad reasoning and high-level planning at higher latency, while embodied policies such as WAMs and VLAs behave more like System~1, enabling fast low-level control. This contrast suggests a promising path forward through dual-system architectures that combine System~2 and System~1~\citep{bjorck2025grootn1,chen2025fisvla}. In such designs, a slower foundation model runs at a lower frequency to interpret world states and plan high-level goals, while a fast embodied policy handles continuous low-level control at high frequencies. Combining dual-system designs with faster foundation-model inference may help make their world knowledge more practical for real-time closed-loop control.

\subsection{Real-World Demands, Capability Gaps, and Evaluation}
\label{sec:future-priorities}

Real-world applications in robotics, interactive simulation, and autonomous decision-making require models that can reason accurately about physical dynamics, respond reliably to continuous interaction, and execute complex multi-step tasks under changing conditions. Current models already perform strongly on foundational perception and narrow single-task settings (\Cref{sec:capability_analysis}). Basic visual understanding reaches 84.4\%--92.3\% on CV-Bench across all ten evaluated T1 models, WBench motion smoothness reaches 0.96--0.99 with temporal flickering at 0.91--0.96~\citep{wbench}, EWMBench scene consistency exceeds 0.80 for seven of eight evaluated models and reaches 0.90~\citep{ewmbench}, and LIBERO success rates cluster at 93.2\%--99.4\% across all seven WAM, VLA, and GWM models~\citep{libero}. However, these capabilities alone are far from sufficient for open-ended physical environments, where reliability depends on much deeper dynamical and interactive competence.

Meeting real-world demands requires closing several critical capability gaps exposed by our evaluation. On the generative and predictive side, real environments require accurate temporal dynamics, adherence to physical laws, and causal and counterfactual reasoning under occlusion and action-conditioned interaction~\citep{clevrer,physicsiqverified,phyground,stevo}. Yet top scores reach only 44.6 on Physics-IQ Verified and 28.5\% on STEVO-Bench, while perceptual leaders such as MUSE-Video rank last on Physics-IQ Verified at 28.2 and on EWMBench Motion at 0.06 (\Cref{sec:video-vs-wm}). Bridging this gap also calls for combining the broad semantic and visual priors of video generation models with the continuous navigation control, geometric consistency, and embodied motion accuracy of general world models. On the interactive and embodied side, practical deployment demands long-horizon state consistency, closed-loop error recovery, bimanual coordination, and robustness to environmental variation~\citep{calvin,robotwin,robodojo}. Across all 13 models evaluated on CALVIN, ten fall below 5\% on five-step SR$_5$ chains, and RoboDojo average success rates peak at 32.1\% under comparable third-party evaluation (\Cref{sec:specialized-embodied-models}).

Evaluation practices must likewise be anchored in real-world utility. Benchmarks should look beyond static visual quality and isolated single-task scores, and avoid relying solely on VLM-based plausibility judgments that can diverge sharply from pixel- and trajectory-level physical accuracy (\Cref{sec:video-vs-wm}). Future benchmarks should therefore pair intrinsic physical, causal, and dynamical tests with controlled downstream task-utility evaluations that hold the policy, action interface, and environment fixed to isolate the actual gain provided by a world model~\citep{dreamgen,worldinworld}. Expanding interactive and multi-step protocols that track step-level retention and closed-loop recovery will also be essential as model paradigms converge~\citep{wbench,worldolympiad}.

\section{Conclusion}
\label{sec:conclusion}

We introduced \mbox{WorldAA}, a unified taxonomy that organizes world model evaluation across four task categories (T1--T4) and eight capability dimensions (C1--C8), together with \mbox{WorldAAKit}, a plugin-based evaluation toolkit that preserves native benchmark protocols and full result traceability. Using this framework and the \mbox{WorldAA} Index, we evaluated 20 models across five model categories and 24 benchmarks spanning understanding, generation, interaction, and embodied execution. Our results show that technical paradigms exhibit distinct strengths with no single paradigm leading across all tasks, and that gains in visual quality, upstream understanding, or scale do not automatically transfer to physical accuracy, interactive control, or long-horizon task utility. Moving forward, meeting real-world demands will require joint progress across both models and benchmarks, advancing physical dynamics, causal reasoning, long-horizon consistency, inference efficiency, and complex downstream execution while aligning evaluation more closely with practical utility.

%% file: sections/06-references.tex
\FloatBarrier
\phantomsection
\addcontentsline{toc}{section}{References}
\bibliographystyle{plainnat}
\bibliography{references}

%% file: sections/07-appendix.tex
\appendix
\counterwithin{table}{section}
\counterwithin{figure}{section}
\renewcommand{\theHtable}{app.\thesection.\arabic{table}}
\renewcommand{\theHfigure}{app.\thesection.\arabic{figure}}

\section{Complete Benchmark Results by Task Category}
\label{app:complete-results}

This appendix reports the complete numerical results underlying the empirical analysis in \Cref{sec:capability_analysis}, organized into one master table for each of the four \mbox{WorldAA} task categories (T1 to T4). All entries preserve the native scale and reporting convention of each benchmark without cross-benchmark normalization. Throughout these tables, ``--'' indicates that a model was not evaluated or is not applicable under the specified benchmark protocol, whereas measured zero scores are reported explicitly as numerical zeros. Bold entries mark the highest directly comparable score within each column.

\subsection{T1: World Understanding}
\label{app:t1-results}

\Cref{tab:app-t1} presents complete results across the 9 T1 benchmarks for all 10 evaluated models, comprising seven foundation models and the three Cosmos~3 general world model variants.

\begin{table}[!htbp]
\centering
\scriptsize
\caption{Complete benchmark results for T1 (World Understanding) across all 10 evaluated models and 9 benchmarks. Bold marks the highest score in each column.}
\label{tab:app-t1}
\begingroup
\setlength{\tabcolsep}{3.0pt}
\renewcommand{\arraystretch}{1.12}
\begin{tabularx}{\linewidth}{@{}Y r r r r r r r r r@{}}
\toprule
\textbf{Model} & \textbf{Video-} & \textbf{Phys-} & \textbf{CV-} & \textbf{Emb-} & \textbf{PIO} & \textbf{CLEV-} & \textbf{MMSI} & \textbf{VSI} & \textbf{VLA-} \\
 & \textbf{MME-v2} & \textbf{Bench} & \textbf{Bench} & \textbf{Spatial} & \textbf{(S1/S2)} & \textbf{RER} & \textbf{Bench} & \textbf{Bench} & \textbf{Bench} \\
\midrule
\multicolumn{10}{@{}l}{\textit{Foundation models (VLM)}} \\
Claude-fable-5.2 & \textbf{57.34} & 75.11 & \textbf{92.27} & \textbf{86.10} & \textbf{60.35} & 86.51 & \textbf{66.10} & 69.96 & \textbf{75.11} \\
GPT-6 Astra & 54.69 & \textbf{76.68} & 85.06 & 81.79 & 59.59 & 85.26 & 61.80 & 66.13 & 65.45 \\
Kimi K3.1 pro & 48.75 & 75.09 & 90.81 & 85.05 & 56.82 & 85.02 & 61.70 & \textbf{72.67} & 65.89 \\
DeepSeek-V4.1-Flash & 41.66 & 65.58 & 89.62 & 84.04 & 35.01 & 65.64 & 43.30 & 58.63 & 60.53 \\
MiniMax M3.1 Flash & 36.59 & 68.27 & 87.38 & 79.62 & 45.56 & 82.57 & 45.50 & 56.41 & 56.94 \\
Qwen3.8-27B & 16.94 & 56.83 & 84.38 & 77.42 & 49.23 & 79.20 & 26.50 & 55.43 & 35.78 \\
Hy-Embodied-VLM-1.0 & 27.34 & 53.51 & 88.92 & 81.07 & 15.33 & 66.53 & 39.50 & 60.09 & 48.75 \\
\midrule
\multicolumn{10}{@{}l}{\textit{General world models (GWM)}} \\
Cosmos 3 Edge 4B & 18.56 & 45.19 & 85.50 & 73.96 & 36.00 & 79.10 & 30.60 & 54.40 & 25.34 \\
Cosmos 3 Nano 16B & 25.25 & 52.15 & 87.08 & 82.28 & 37.60 & 81.63 & 35.50 & 57.23 & 47.73 \\
Cosmos 3 Super 64B & 27.81 & 58.15 & 89.31 & 83.90 & 50.24 & \textbf{87.43} & 40.20 & 63.25 & 51.98 \\
\bottomrule
\end{tabularx}
\endgroup
\tablenote{All T1 scores are reported on each benchmark's native scale (0--100). Video-MME-v2 reports overall accuracy; PIO reports S1/S2 visual grounding score; VLABench reports Total Score.}
\end{table}

\clearpage

\subsection{T2: World Generation and Prediction}
\label{app:t2-results}

\Cref{tab:app-t2} presents complete results across the 4 T2 benchmarks (five metric columns, keeping WorldModelBench text-to-video and image-to-video separate) for all 9 evaluated models spanning video generation models, general world models, and world action models.

\begin{table}[!htbp]
\centering
\footnotesize
\caption{Complete benchmark results for T2 (World Generation and Prediction) across all 9 evaluated models and 4 benchmarks. Bold marks the highest score in each column; ``--'' denotes not evaluated or not applicable under the subprotocol.}
\label{tab:app-t2}
\begingroup
\setlength{\tabcolsep}{5pt}
\renewcommand{\arraystretch}{1.12}
\begin{tabularx}{\linewidth}{@{}Y r r r r r@{}}
\toprule
 & \textbf{VBench-2.0} & \multicolumn{2}{c}{\textbf{WorldModelBench}} & \textbf{PhyGround} & \textbf{Physics-IQ} \\
\cmidrule(lr){3-4}
\textbf{Model} & \textbf{T2V} & \textbf{T2V} & \textbf{I2V} & \textbf{Score} & \textbf{Verified} \\
\midrule
\multicolumn{6}{@{}l}{\textit{Video generation models (Video)}} \\
MUSE-Video & \textbf{72.25} & \textbf{9.48} & \textbf{9.42} & 3.17 & 28.21 \\
Seedance 2.5 & 64.92 & 9.37 & 9.29 & \textbf{3.18} & 43.79 \\
MiniMax H3 & 63.81 & 9.38 & 9.27 & 3.09 & 40.07 \\
Wan2.2 A14B & 58.89 & 9.38 & 8.92 & 3.00 & 33.85 \\
\midrule
\multicolumn{6}{@{}l}{\textit{General world models (GWM)}} \\
Cosmos 3 Edge 4B & 49.39 & 7.81 & 7.29 & 2.61 & 32.30 \\
Cosmos 3 Nano 16B & 57.00 & 8.83 & 7.91 & 2.84 & 35.00 \\
Cosmos 3 Super 64B & 60.55 & 9.00 & 8.43 & 3.01 & \textbf{44.63} \\
LingBot-World 2.0 & -- & -- & 8.10 & 2.62 & 28.37 \\
\midrule
\multicolumn{6}{@{}l}{\textit{World action models (WAM)}} \\
VPP2 & -- & -- & -- & -- & 35.27 \\
\bottomrule
\end{tabularx}
\endgroup
\tablenote{WorldModelBench text-to-video (T2V) and image-to-video (I2V) subprotocols are reported separately on their native 0--10 scale. VBench-2.0 T2V and Physics-IQ Verified are reported on a 0--100 scale, and PhyGround on its native score scale. LingBot-World~2.0 is evaluated under image-conditioned protocols only; VPP2 is evaluated on Physics-IQ Verified.}
\end{table}

\clearpage

\subsection{T3: Interactive World Response}
\label{app:t3-results}

\Cref{tab:app-t3} summarizes primary results across the 7 T3 benchmarks for all 10 evaluated models. Because several T3 benchmarks aggregate multiple distinct interactive, geometric, and physical submetrics, detailed submetric breakdowns for WBench, EWMBench, WorldOlympiad, and World-in-World are reported separately in \Cref{app:t3-submetrics}.

\begin{table}[!htbp]
\centering
\scriptsize
\caption{Complete primary benchmark results for T3 (Interactive World Response) across all 10 evaluated models and 7 benchmarks. Bold marks the highest score in each column; ``--'' denotes not evaluated or incompatible protocol. Granular submetrics are provided in \Cref{app:t3-submetrics}.}
\label{tab:app-t3}
\begingroup
\setlength{\tabcolsep}{3.0pt}
\renewcommand{\arraystretch}{1.12}
\begin{tabularx}{\linewidth}{@{}Y r r r r r r r r@{}}
\toprule
 & \textbf{STEVO} & \textbf{WBench} & \textbf{EWMBench} & \multicolumn{2}{c}{\textbf{DreamGen}} & \textbf{WorldOlym.} & \textbf{RBench} & \textbf{World-in-} \\
\cmidrule(lr){5-6}
\textbf{Model} & \textbf{SR (\%)} & \textbf{Overall} & \textbf{Overall} & \textbf{IF} & \textbf{PA} & \textbf{Overall} & \textbf{Score} & \textbf{World} \\
\midrule
\multicolumn{9}{@{}l}{\textit{Video generation models (Video)}} \\
MUSE-Video & \textbf{28.51} & 0.7512 & 0.4779 & \textbf{67.65} & \textbf{18.14} & 0.5950 & \textbf{0.8174} & \textbf{62.96} \\
Seedance 2.5 & 27.60 & 0.7409 & 0.6378 & 65.08 & 17.18 & 0.6855 & 0.7844 & 59.43 \\
MiniMax H3 & 26.24 & 0.7088 & 0.5979 & 57.14 & 14.44 & \textbf{0.7066} & 0.7712 & 49.49 \\
Wan2.2 A14B & 25.34 & 0.6775 & 0.4858 & 11.90 & 10.86 & 0.6821 & 0.6708 & 47.09 \\
\midrule
\multicolumn{9}{@{}l}{\textit{General world models (GWM)}} \\
Cosmos 3 Edge 4B & 0.90 & 0.6015 & 0.5513 & 17.46 & 9.61 & 0.5159 & 0.3288 & 47.59 \\
Cosmos 3 Nano 16B & 4.98 & 0.6381 & 0.6457 & 48.41 & 8.49 & 0.5969 & 0.5592 & 47.80 \\
Cosmos 3 Super 64B & 18.55 & 0.6672 & \textbf{0.6756} & 51.59 & 10.16 & 0.6274 & 0.7030 & 49.70 \\
LingBot-World 2.0 & 4.07 & \textbf{0.7650}\rlap{\textsuperscript{*}} & 0.5179 & 1.59 & 11.90 & 0.5982 & 0.5069 & 48.27 \\
Matrix-Game 3.5 & 12.67 & 0.7309\rlap{\textsuperscript{*}} & -- & -- & -- & 0.5745 & -- & 43.65 \\
\midrule
\multicolumn{9}{@{}l}{\textit{World action models (WAM)}} \\
VPP2 & 11.76 & -- & -- & -- & -- & -- & 0.5183 & -- \\
\bottomrule
\end{tabularx}
\endgroup
\tablenote{STEVO-Bench uses a Qwen judge with an all-five-submetrics pass criterion and is not directly comparable to official Gemini-judged results. RBench uses \texttt{Qwen3-VL-235B-A22B-Instruct} as judge. \textsuperscript{*}On WBench, interaction scores for LingBot-World~2.0 and Matrix-Game~3.5 cover navigation trajectories only; Matrix-Game~3.5 Overall is the equal-weight mean of the five top-level WBench dimensions. EWMBench Overall is the equal-weight mean of Scene, Motion, and Semantics. World-in-World reports the composite score across AR, A-EQA, ImageNav, and Manipulation (0--100).}
\end{table}

\clearpage

\subsection{T4: Action, Planning, and Task Utility}
\label{app:t4-results}

\Cref{tab:app-t4} reports complete results across the 4 T4 manipulation benchmarks for all 13 evaluated models, including the full CALVIN sequential task-chain success rates (SR$_1$ through SR$_5$) and mean completed chain length.

\begin{table}[!htbp]
\centering
\scriptsize
\caption{Complete benchmark results for T4 (Action, Planning, and Task Utility) across all 13 evaluated models and 4 benchmarks, including full CALVIN task-chain success rates (SR$_1$--SR$_5$) and average completed chain length. Bold marks the highest directly comparable score in each column; ``--'' denotes no directly comparable entry, whereas \texttt{0.0} denotes a measured zero score.}
\label{tab:app-t4}
\begingroup
\setlength{\tabcolsep}{2.6pt}
\renewcommand{\arraystretch}{1.12}
\begin{tabularx}{\linewidth}{@{}Y r r r r r r r r r r@{}}
\toprule
 & \multicolumn{6}{c}{\textbf{CALVIN}} & \textbf{LIBERO} & \textbf{RoboTwin} & \multicolumn{2}{c}{\textbf{RoboDojo (Sim)}} \\
\cmidrule(lr){2-7}\cmidrule(lr){10-11}
\textbf{Model} & \textbf{SR$_1$} & \textbf{SR$_2$} & \textbf{SR$_3$} & \textbf{SR$_4$} & \textbf{SR$_5$} & \textbf{Avg.\ Len} & \textbf{SR (\%)} & \textbf{SR (\%)} & \textbf{Avg.\ SR} & \textbf{Score} \\
\midrule
\multicolumn{11}{@{}l}{\textit{Foundation models (VLM)}} \\
Claude-fable-5.2 & 52.5 & 33.5 & 16.5 & 10.0 & 4.5 & 1.170 & 64.20 & \textbf{73.80} & \textbf{64.90} & -- \\
GPT-6 Astra & 85.5 & 70.0 & 53.5 & 42.5 & 28.0 & 2.795 & 54.75 & 53.20 & 22.48 & 28.97 \\
Kimi K3.1 pro & 57.8 & 27.4 & 14.3 & 6.5 & 3.1 & 1.091 & 6.40 & 25.80 & 0.58 & 1.20 \\
DeepSeek-V4.1-Flash & 47.1 & 20.1 & 7.8 & 2.8 & 1.1 & 0.789 & 16.00 & 10.20 & 1.00 & 1.73 \\
MiniMax M3.1 Flash & 27.5 & 8.4 & 2.1 & 0.6 & 0.3 & 0.389 & 2.55 & 13.40 & 0.50 & 0.64 \\
Qwen3.8-27B & 6.9 & 0.4 & 0.0 & 0.0 & 0.0 & 0.073 & 0.20 & 9.50 & 0.50 & 0.63 \\
\midrule
\multicolumn{11}{@{}l}{\textit{General world models (GWM)}} \\
Cosmos 3 Edge 4B & 38.5 & 11.5 & 2.2 & 0.3 & 0.0 & 0.525 & 93.15 & 11.84 & 0.32 & 1.26 \\
Cosmos 3 Nano 16B & 44.1 & 16.0 & 4.5 & 0.9 & 0.1 & 0.656 & 96.30 & 26.94 & 0.62 & 2.57 \\
Cosmos 3 Super 64B & 34.0 & 9.1 & 2.5 & 0.1 & 0.0 & 0.457 & 98.25 & 45.60 & 1.55 & 3.95 \\
\midrule
\multicolumn{11}{@{}l}{\textit{World action models (WAM)}} \\
InternW0-$\Delta$ & \textbf{99.6} & \textbf{94.7} & \textbf{88.4} & \textbf{82.9} & \textbf{76.4} & \textbf{4.420} & \textbf{99.40} & 69.24 & 17.28 & 23.40 \\
VPP2 & 67.5 & 37.8 & 20.2 & 9.2 & 4.6 & 1.393 & 98.00 & 53.10 & 32.13 & \textbf{39.08} \\
OpenWAM-$\alpha$ & 53.8 & 20.5 & 6.9 & 2.2 & 0.4 & 0.838 & 95.90 & 47.04 & 9.80 & 15.27 \\
\midrule
\multicolumn{11}{@{}l}{\textit{Vision-language-action models (VLA)}} \\
$\pi$0.5 & 92.3 & 83.2 & 74.7 & 65.9 & 57.2 & 3.733 & 96.95 & 24.04 & 6.32 & 10.52 \\
\bottomrule
\end{tabularx}
\endgroup
\tablenote{CALVIN SR$_1$--SR$_5$, LIBERO SR, RoboTwin~2.0 SR, and RoboDojo Avg.\ SR are reported as percentages (\%); CALVIN Avg.\ Len reports the mean number of consecutive tasks completed (0--5); RoboDojo Score reports Avg.\ Score.}
\end{table}

\clearpage

\section{Submetric Breakdowns for Multi-Metric T3 Benchmarks}
\label{app:t3-submetrics}

Four T3 benchmarks (WBench, EWMBench, WorldOlympiad, and World-in-World) combine heterogeneous perceptual, geometric, physical, and interactive criteria into composite scores. Tables~\ref{tab:app-wbench}--\ref{tab:app-wo-wiw} report their underlying submetrics to support the granular comparisons in \Cref{sec:video-vs-wm}.

\begin{table}[!htbp]
\centering
\scriptsize
\caption{WBench submetric breakdown across 9 evaluated models, showing the five top-level dimensions and six fine-grained metrics analyzed in \Cref{sec:video-vs-wm}. Bold marks the highest score in each column; ``--'' denotes not applicable under navigation-only interaction evaluation.}
\label{tab:app-wbench}
\begingroup
\setlength{\tabcolsep}{2.5pt}
\renewcommand{\arraystretch}{1.12}
\begin{tabularx}{\linewidth}{@{}Y r r r r r r r r r r r@{}}
\toprule
 & \multicolumn{5}{c}{\textbf{Top-Level Dimensions}} & \multicolumn{6}{c}{\textbf{Selected Fine-Grained Metrics}} \\
\cmidrule(lr){2-6}\cmidrule(lr){7-12}
\textbf{Model} & \textbf{Qual.} & \textbf{Sett.} & \textbf{Inter.} & \textbf{Cons.} & \textbf{Phys.} & \textbf{Mot.} & \textbf{Flick.} & \textbf{Navi.} & \textbf{Event} & \textbf{Subj.} & \textbf{Caus.} \\
\midrule
\multicolumn{12}{@{}l}{\textit{Video generation models (Video)}} \\
MUSE-Video & \textbf{0.8159} & 0.8287 & 0.7269 & 0.7427 & \textbf{0.6420} & 0.9742 & 0.9218 & 0.6160 & \textbf{0.9168} & \textbf{0.9392} & \textbf{0.6907} \\
Seedance 2.5 & 0.7856 & 0.8147 & 0.6874 & 0.8279 & 0.5891 & \textbf{0.9878} & \textbf{0.9598} & 0.6952 & 0.7325 & 0.7358 & 0.5598 \\
MiniMax H3 & 0.7831 & \textbf{0.8529} & 0.5306 & 0.7948 & 0.5824 & 0.9811 & 0.9452 & 0.6586 & 0.6162 & 0.6541 & 0.5840 \\
Wan2.2 A14B & 0.7757 & 0.8276 & 0.4928 & 0.7956 & 0.4959 & 0.9670 & 0.9289 & 0.6136 & 0.5714 & 0.5927 & 0.4252 \\
\midrule
\multicolumn{12}{@{}l}{\textit{General world models (GWM)}} \\
Cosmos 3 Edge 4B & 0.7549 & 0.7373 & 0.4024 & 0.7338 & 0.3790 & 0.9743 & 0.9383 & 0.6249 & 0.3316 & 0.4111 & 0.2422 \\
Cosmos 3 Nano 16B & 0.7443 & 0.8192 & 0.4514 & 0.7571 & 0.4184 & 0.9825 & 0.9528 & 0.5945 & 0.4789 & 0.5387 & 0.3138 \\
Cosmos 3 Super 64B & 0.7631 & 0.8203 & 0.4833 & 0.7606 & 0.5088 & 0.9815 & 0.9495 & 0.5873 & 0.5344 & 0.5532 & 0.4697 \\
LingBot-World 2.0 & 0.8157 & 0.7361 & 0.8282\rlap{\textsuperscript{*}} & \textbf{0.8633} & 0.5817 & 0.9649 & 0.9146 & 0.8282 & -- & -- & 0.5485 \\
Matrix-Game 3.5 & 0.7671 & 0.7020 & \textbf{0.8472}\rlap{\textsuperscript{*}} & 0.8459 & 0.4921 & 0.9757 & 0.9237 & \textbf{0.8472} & -- & -- & 0.4068 \\
\bottomrule
\end{tabularx}
\endgroup
\tablenote{Column abbreviations: Qual.\ (Quality), Sett.\ (Setting), Inter.\ (Interaction), Cons.\ (Consistency), Phys.\ (Physical), Mot.\ (Motion Smoothness), Flick.\ (Temporal Flickering), Navi.\ (Navigation Trajectory), Event (Event Edit Adherence), Subj.\ (Subject Action Adherence), and Caus.\ (Causal Fidelity). \textsuperscript{*}Interaction scores for LingBot-World~2.0 and Matrix-Game~3.5 cover navigation trajectories only.}
\end{table}

\begin{table}[!htbp]
\centering
\scriptsize
\caption{Complete EWMBench submetric breakdown across all 8 evaluated models. Bold marks the highest score in each directional metric column.}
\label{tab:app-ewmbench}
\begingroup
\setlength{\tabcolsep}{2.4pt}
\renewcommand{\arraystretch}{1.12}
\begin{tabularx}{\linewidth}{@{}Y r r r r r r r r r r@{}}
\toprule
 & \multicolumn{3}{c}{\textbf{Aggregated Blocks}} & \multicolumn{3}{c}{\textbf{Motion Components}} & \multicolumn{3}{c}{\textbf{Semantics Components}} & \textbf{Aux.} \\
\cmidrule(lr){2-4}\cmidrule(lr){5-7}\cmidrule(lr){8-10}
\textbf{Model} & \textbf{Scene} & \textbf{Motion} & \textbf{Sem.} & \textbf{HSD} & \textbf{Dyn.} & \textbf{nDTW} & \textbf{BLEU} & \textbf{CLIP} & \textbf{Logic} & \textbf{Div.} \\
\midrule
\multicolumn{11}{@{}l}{\textit{Video generation models (Video)}} \\
MUSE-Video & 0.8103 & 0.0603 & 0.5630 & 0.0744 & 0.0329 & 0.0737 & 0.0491 & 0.6716 & 0.9683 & 0.0750 \\
Seedance 2.5 & 0.8381 & 0.3708 & \textbf{0.7046} & 0.3418 & 0.4058 & 0.3647 & 0.2295 & \textbf{0.9001} & \textbf{0.9841} & 0.0278 \\
MiniMax H3 & 0.8422 & 0.2807 & 0.6708 & 0.3155 & 0.2071 & 0.3195 & 0.1975 & 0.8943 & 0.9206 & 0.0246 \\
Wan2.2 A14B & 0.6750 & 0.1460 & 0.6364 & 0.1774 & 0.0972 & 0.1635 & 0.1647 & 0.8716 & 0.8730 & 0.0481 \\
\midrule
\multicolumn{11}{@{}l}{\textit{General world models (GWM)}} \\
Cosmos 3 Edge 4B & 0.8087 & 0.2006 & 0.6447 & 0.2113 & 0.2119 & 0.1786 & 0.1862 & 0.8907 & 0.8571 & 0.0300 \\
Cosmos 3 Nano 16B & 0.8798 & 0.3647 & 0.6927 & 0.3750 & 0.3275 & 0.3915 & \textbf{0.2635} & 0.8939 & 0.9206 & 0.0243 \\
Cosmos 3 Super 64B & \textbf{0.9019} & \textbf{0.4406} & 0.6845 & \textbf{0.4422} & \textbf{0.4415} & \textbf{0.4380} & 0.2039 & 0.8971 & 0.9524 & 0.0180 \\
LingBot-World 2.0 & 0.8167 & 0.1161 & 0.6209 & 0.1488 & 0.0840 & 0.1154 & 0.1548 & 0.8509 & 0.8571 & 0.0520 \\
\bottomrule
\end{tabularx}
\endgroup
\tablenote{Scene equals scene consistency; Motion is the unweighted mean of HSD, Dynamics (Dyn.), and nDTW; Semantics (Sem.) is the unweighted mean of BLEU, normalized CLIP score (CLIP), and Logic Constraints (Logic). Overall in \Cref{tab:app-t3} equals $(\text{Scene} + \text{Motion} + \text{Semantics})/3$. Diversity (Div.) measures cross-trial variation across three trials and is excluded from Overall.}
\end{table}

\clearpage

\par\noindent\begin{minipage}{\linewidth}
\centering
\scriptsize
\captionsetup{hypcap=false}
\captionof{table}{Complete submetric breakdowns for WorldOlympiad (0--1 scale) and World-in-World (0--100 scale) across the 9 evaluated models. Bold marks the highest score in each column.}
\label{tab:app-wo-wiw}
\begingroup
\setlength{\tabcolsep}{3.2pt}
\renewcommand{\arraystretch}{1.12}
\begin{tabularx}{\linewidth}{@{}Y r r r r r r r r@{}}
\toprule
 & \multicolumn{4}{c}{\textbf{WorldOlympiad}} & \multicolumn{4}{c}{\textbf{World-in-World}} \\
\cmidrule(lr){2-5}\cmidrule(lr){6-9}
\textbf{Model} & \textbf{Phys.} & \textbf{3D Cons.} & \textbf{Inter.} & \textbf{CLIP} & \textbf{AR} & \textbf{A-EQA} & \textbf{ImageNav} & \textbf{Manip.} \\
\midrule
\multicolumn{9}{@{}l}{\textit{Video generation models (Video)}} \\
MUSE-Video & 0.7620 & 0.3312 & 0.6919 & 0.3125 & \textbf{75.00} & \textbf{61.11} & \textbf{85.71} & 30.00 \\
Seedance 2.5 & 0.8952 & 0.3824 & 0.7788 & \textbf{0.3199} & \textbf{75.00} & 55.56 & 57.14 & \textbf{50.00} \\
MiniMax H3 & \textbf{0.9039} & \textbf{0.4217} & 0.7943 & 0.3108 & 66.97 & 48.64 & 36.11 & 46.23 \\
Wan2.2 A14B & 0.9031 & 0.3486 & \textbf{0.7945} & 0.3103 & 65.52 & 45.24 & 36.11 & 41.50 \\
\midrule
\multicolumn{9}{@{}l}{\textit{General world models (GWM)}} \\
Cosmos 3 Edge 4B & 0.8126 & 0.2679 & 0.4671 & 0.2881 & 55.54 & 46.74 & 43.06 & 45.00 \\
Cosmos 3 Nano 16B & 0.8618 & 0.3298 & 0.5991 & 0.3062 & 60.80 & 43.34 & 43.06 & 44.00 \\
Cosmos 3 Super 64B & 0.8897 & 0.3285 & 0.6641 & 0.3134 & 61.89 & 46.47 & 44.44 & 46.00 \\
LingBot-World 2.0 & 0.8292 & 0.3588 & 0.6065 & 0.3081 & 63.34 & 44.97 & 40.28 & 44.50 \\
Matrix-Game 3.5 & 0.8012 & 0.3881 & 0.5342 & 0.2989 & 53.36 & 48.78 & 28.47 & 44.00 \\
\bottomrule
\end{tabularx}
\endgroup
\tablenote{WorldOlympiad submetrics cover Physical (Phys.), 3D Consistency (3D Cons.), Interaction (Inter.), and CLIP alignment. World-in-World subtasks cover Active Recognition (AR), Active Embodied Question Answering (A-EQA), Image-Goal Navigation (ImageNav), and Manipulation (Manip.), whose unweighted mean corresponds to the composite score in \Cref{tab:app-t3}.}
\end{minipage}\par

\clearpage

\section{Model Inventory and Evaluation Coverage}
\label{app:model-coverage}

\Cref{tab:app-model-coverage} summarizes the paradigm assignment and task-category evaluation coverage of all 20 models included across the 24 benchmarks in this report. Across the four task categories, only the Cosmos~3 family completes all 24 benchmarks within a single architecture, whereas the remaining paradigms cover subsets aligned with their input and output interfaces.

\begin{table}[!htbp]
\centering
\footnotesize
\caption{Inventory and benchmark coverage of the 20 evaluated models across the four \mbox{WorldAA} task categories (24 benchmarks in total).}
\label{tab:app-model-coverage}
\begingroup
\setlength{\tabcolsep}{5pt}
\renewcommand{\arraystretch}{1.10}
\begin{tabularx}{\linewidth}{@{}Y c r r r r r@{}}
\toprule
\textbf{Model Variant} & \textbf{Paradigm} & \textbf{T1 (/9)} & \textbf{T2 (/4)} & \textbf{T3 (/7)} & \textbf{T4 (/4)} & \textbf{Total (/24)} \\
\midrule
\multicolumn{7}{@{}l}{\textit{Foundation models (VLM)}} \\
Claude-fable-5.2~\citep{claudefable52_2026} & VLM & 9 & -- & -- & 4 & 13 \\
GPT-6 Astra~\citep{gpt6astra_2026} & VLM & 9 & -- & -- & 4 & 13 \\
Kimi K3.1 pro~\citep{kimik31_2026} & VLM & 9 & -- & -- & 4 & 13 \\
DeepSeek-V4.1-Flash~\citep{deepseekv41_2026} & VLM & 9 & -- & -- & 4 & 13 \\
MiniMax M3.1 Flash~\citep{minimaxm31_2026} & VLM & 9 & -- & -- & 4 & 13 \\
Qwen3.8-27B~\citep{qwen38_2026} & VLM & 9 & -- & -- & 4 & 13 \\
Hy-Embodied-VLM-1.0~\citep{hyembodied2026} & VLM & 9 & -- & -- & -- & 9 \\
\midrule
\multicolumn{7}{@{}l}{\textit{Video generation models (Video)}} \\
MUSE-Video~\citep{musevideo_2026} & Video & -- & 4 & 7 & -- & 11 \\
Seedance 2.5~\citep{seedance25_2026} & Video & -- & 4 & 7 & -- & 11 \\
MiniMax H3~\citep{minimaxh3_2026} & Video & -- & 4 & 7 & -- & 11 \\
Wan2.2 A14B~\citep{wan2025} & Video & -- & 4 & 7 & -- & 11 \\
\midrule
\multicolumn{7}{@{}l}{\textit{General world models (GWM)}} \\
Cosmos 3 Edge 4B~\citep{cosmos3_2026} & GWM & 9 & 4 & 7 & 4 & 24 \\
Cosmos 3 Nano 16B~\citep{cosmos3_2026} & GWM & 9 & 4 & 7 & 4 & 24 \\
Cosmos 3 Super 64B~\citep{cosmos3_2026} & GWM & 9 & 4 & 7 & 4 & 24 \\
LingBot-World 2.0~\citep{lingbotworld2_2026} & GWM & -- & 3 & 7 & -- & 10 \\
Matrix-Game 3.5~\citep{matrixgame35_2026} & GWM & -- & -- & 4 & -- & 4 \\
\midrule
\multicolumn{7}{@{}l}{\textit{World action models (WAM)}} \\
InternW0-$\Delta$~\citep{internw0_2026} & WAM & -- & -- & -- & 4 & 4 \\
VPP2~\citep{vpp2_2026} & WAM & -- & 1 & 2 & 4 & 7 \\
OpenWAM-$\alpha$~\citep{openwam2026} & WAM & -- & -- & -- & 4 & 4 \\
\midrule
\multicolumn{7}{@{}l}{\textit{Vision-language-action models (VLA)}} \\
$\pi$0.5~\citep{pi05_2025} & VLA & -- & -- & -- & 4 & 4 \\
\bottomrule
\end{tabularx}
\endgroup
\tablenote{Counts indicate the number of benchmarks with recorded evaluation results in each task category; ``--'' denotes no evaluated benchmarks in that category. OpenWAM-$\alpha$ is counted across all 4 T4 benchmarks using its confirmed RoboTwin~2.0 C2R SR (47.04\%), which matches the Randomized/Hard SR column in \Cref{tab:app-t4}.}
\end{table}

\clearpage

\section{Capability-to-Benchmark and Subset Mapping}
\label{app:capability-mapping}
A benchmark can score several properties of the same model output. We assign
each question subset, task, or scoring dimension to a capability according to
what earns credit. For example, DreamGen evaluates both whether a video follows
the instruction and whether the depicted interaction is physically plausible.
Its instruction-following score informs C2 and its physics-alignment score
informs C5. The mapping also records whether a score measures an answer, a
generated sequence, a proposed plan, or an executed action. This distinction
determines which models can be compared on the same task.

\paragraph{Capability definitions.}
\begin{description}
\item[C1. Visual Quality.] Do the generated images look clear and natural?
WBench supplies separate imaging and aesthetic quality scores.
\item[C2. Setting and Control Adherence.] Does the output satisfy the specified
subject, scene, or instruction? WBench's setting score evaluates subject and
scene adherence. DreamGen evaluates instruction following.
\item[C3. World State Representation.] Can the model identify objects and
their attributes, quantities, or spatial relations? CV-Bench measures
counting, relations, depth, and distance. A question about spatial layout
can be answered from multiple frames and still measure C3. A score for
geometric consistency of a generated view requires a separate generation
protocol.
\item[C4. Temporal Dynamics.] Can the model determine the order or motion of
events, or generate a sequence that follows a reference trajectory? We
distinguish questions about an observed sequence from motion scores on a
generated sequence. These require different outputs.
\item[C5. Physical Reasoning and Plausibility.] \emph{Physical understanding} asks a model
to reason about a physical process, as in PhysBench questions on collisions,
fluids, or mass. \emph{Physical generation} evaluates the plausibility of a
generated process. Physics-IQ scores a video continuation, DreamGen provides
a physics-alignment score, and WorldOlympiad provides a physical-plausibility
score. The two groups support separate comparisons.
\item[C6. Causal and Counterfactual Reasoning.] Can the model identify the
cause of an event or infer what would change under a specified intervention?
CLEVRER measures both through question answering. A judge's rating of causal
fidelity in a generated video provides complementary evidence about the
depicted sequence.
\item[C7. World State Consistency.] Does a state persist or evolve in the
expected way when direct observation is interrupted? STEVO-Bench measures one
instance of this capability: state evolution during occlusion. The end-to-end
score also depends on whether the model produces the specified occlusion and
trigger.
\item[C8. Goal Achievement and Downstream Utility.] Can the model produce a useful plan or enable
an agent to complete a task? VLABench evaluates an offline plan against a
reference. LIBERO, RoboTwin, and RoboDojo measure success in an environment.
We report planning and closed-loop execution separately.
\end{description}

\paragraph{From native measures to capability scores.}
For each comparison, fix the set of benchmark sources \(B_g\), where \(g\)
identifies a capability or a group within it, such as physical generation within C5.
For model \(m\), \(s_{m,b,g}\) is benchmark \(b\)'s score for that group.
We use each native metric's unit and retain the published aggregation rule
when adopting a benchmark-defined composite. We specify the rule separately
for combinations defined in this appendix.
For a binary question subset, accuracy is the number of correct answers
divided by the number of evaluated questions, with the benchmark's own rule
for an entirely correct answer. For a graded output, the input is the native
quality or alignment score. A proportion on \([0,1]\) is multiplied by 100.
Percentages already have the required scale. We retain a benchmark's native
composite as a single contribution when its components measure the same
target. A parent metric and its components contribute only once.
Measures with an unresolved scale, direction, or attribution are listed
separately pending a documented conversion or a run-matched export.

For each group \(g\), the overall leaderboard weight \(w_b\) of each source benchmark \(b\in B_g\) is given in \Cref{app:evaluation-weights}. For any model with a valid score from every source in \(B_g\), we compute
\[
 S_{m,g}=\frac{\sum_{b\in B_g} w_b\,s_{m,b,g}}{\sum_{b\in B_g} w_b}.
\]
The denominator is fixed for every model in the group. The ratios for groups with multiple sources are given below.
\begin{center}
\begin{tabular}{@{}lll@{}}
\toprule
Group & Benchmarks in weight order & Relative weights \\
\midrule
C2 & WBench, DreamGen & \(4:3\) \\
C3 & CV-Bench, EmbSpatial-Bench & \(2:1\) \\
C5-G & Physics-IQ, DreamGen, WorldOlympiad & \(2:3:2\) \\
C8 & LIBERO, RoboTwin 2.0, RoboDojo / Sim & \(2:8:7\) \\
\bottomrule
\end{tabular}
\end{center}
For example, Cosmos~3 Super 64B scores 44.63 on Physics-IQ, 10.16 on DreamGen physics alignment, and 88.97 on WorldOlympiad physical plausibility. Their overall weights are 2.50\%, 3.75\%, and 2.50\%, respectively. The resulting physical-generation score is
\[
 S_{\mathrm{Cosmos\ Super},\,\mathrm{C5\text{-}G}}
 = \frac{2(44.63)+3(10.16)+2(88.97)}{7}=42.53 \quad\text{(rounded).}
\]
C1 (WBench), C4 (EWMBench), C5-U (PhysBench), C6 (CLEVRER), and C7 (STEVO-Bench) each have one benchmark source with normalized weight 1. Within each benchmark we retain the scoring rule for its questions or metrics. For example, the two CLEVRER question types contribute their respective per-question accuracies in equal proportions.
For the physical-understanding comparison, we use six PhysBench subtypes
identified in the pilot mapping: \texttt{collision}, \texttt{fluid},
\texttt{mass}, \texttt{throwing}, \texttt{temperature}, and \texttt{chemistry}.
For matched runs, the score is 100 times the sum of correct answers over the
six subtypes divided by their total number of evaluated questions. Each
evaluated question thus has the same weight within this selection. The source
set and aggregation weights belong to the reported version of each score.

\clearpage
\paragraph{Physical understanding and physical generation.}
The understanding column pools the six PhysBench subtypes. The generation column combines Physics-IQ, DreamGen, and WorldOlympiad for models with all three results. The correct/evaluated column gives the raw PhysBench counts. A dash denotes an unavailable capability score.
\par\smallskip\noindent
\begingroup\footnotesize
\setlength{\tabcolsep}{0pt}
\renewcommand{\arraystretch}{1.10}
\begin{tabular}{@{}>{\raggedright\arraybackslash}p{.33\linewidth}@{\hspace{.02\linewidth}}>{\raggedleft\arraybackslash}p{.24\linewidth}@{\hspace{.02\linewidth}}>{\raggedleft\arraybackslash}p{.17\linewidth}@{\hspace{.02\linewidth}}>{\raggedleft\arraybackslash}p{.17\linewidth}@{}}
\toprule
Model & Correct / evaluated & Under\-standing & Gen\-eration \\
\midrule
Cosmos 3 Edge 4B & 996/2,164 & 46.03 & 36.56 \\
Cosmos 3 Nano 16B & 1,040/2,164 & 48.06 & 38.26 \\
Cosmos 3 Super 64B & 1,123/2,164 & 51.89 & 42.53 \\
GPT-6 Astra & 1,538/2,164 & 71.07 & --- \\
Hy-Embodied-VLM-1.0 & 1,073/2,164 & 49.58 & --- \\
LingBot-World 2.0 & --- & --- & 36.90 \\
MiniMax H3 & --- & --- & 43.46 \\
MUSE-Video & --- & --- & 37.61 \\
Qwen3.8-27B & 968/2,164 & 44.73 & --- \\
Seedance 2.5 & --- & --- & 45.45 \\
Wan2.2 A14B & --- & --- & 40.13 \\
\bottomrule
\end{tabular}
\endgroup
\par

\paragraph{Coverage and comparability.}
We distinguish a capability assignment from eligibility for an aggregate
score. A benchmark may publish a mixed overall value while its evaluation
protocol defines several relevant subscales. Each subscale can be mapped;
scoring it requires a result for the corresponding model, run, and subscale.
A measured zero contributes its assigned weight. If any designated benchmark metric is unavailable, we omit that model's capability score and rank for the group. Individual benchmark results remain available in the benchmark tables. Protocol-specific comparisons further require compatible task selections, model inputs, training settings, and evaluation protocols.

\paragraph{Capability coverage summary.}
Across the 20 evaluated models shown in \Cref{fig:capability-score-heatmap} and nine capability groups (including the two C5 groups), 76 of the 180 model--group pairs meet the full-coverage requirement, while the remaining 104 have no aggregate capability score. Matrix-Game~3.5 lacks the designated DreamGen metric for C2 and two of the three physical-generation metrics for C5-G. VPP2 also lacks two C5-G metrics. Both models retain their scores for groups with complete coverage.

For C3, the evaluation team confirmed that the CV-Bench entries for Hy-Embodied-VLM-1.0, Claude-fable-5.2, Kimi K3.1 pro, MiniMax M3.1 Flash, and DeepSeek-V4.1-Flash report official combined accuracy. All five also have EmbSpatial-Bench scores, yielding full C3 coverage. For C8, the team confirmed that OpenWAM-$\alpha$'s RoboTwin~2.0 C2R success rate of 47.04\% matches the Randomized/Hard metric used here. With 95.90\% on LIBERO and 9.80\% on RoboDojo/Sim (\Cref{tab:app-t4}), its score is \((2\times95.90+8\times47.04+7\times9.80)/17=37.45\) after rounding (3/3 sources).

\paragraph{Benchmark subsets and scoring dimensions.}
The table gives the model output, benchmark subset or metric, and use for each mapped entry. Scored entries contribute to the indicated capability group. Supplementary entries provide separate evidence. Pending entries require a matched score or a check on attribution. Reference entries document combined or diagnostic fields.
\begingroup
\small
\setlength{\parindent}{0pt}
\setlength{\tabcolsep}{0pt}
\def\wmcapmappinggroup#1{\par\medskip\noindent\textbf{#1}\par\nobreak\smallskip}
\def\wmcapmappingrow#1#2#3#4{%
  \wmcapmappingsplit#2\wmcapend{#1}{#3}{#4}}
\def\wmcapmappingsplit#1; #2\wmcapend#3#4#5{%
  \wmcapmappingcells{#3}{#1}{#2}{#4}{#5}}
\def\wmcapmappingcells#1#2#3#4#5{\par\noindent
  \begin{tabular}{@{}>{\raggedright\arraybackslash}p{.185\linewidth}@{\hspace{.012\linewidth}}%
    >{\raggedright\arraybackslash}p{.168\linewidth}@{\hspace{.012\linewidth}}%
    >{\raggedright\arraybackslash}p{.178\linewidth}@{\hspace{.012\linewidth}}%
    >{\raggedright\arraybackslash}p{.269\linewidth}@{\hspace{.012\linewidth}}%
    >{\raggedright\arraybackslash}p{.152\linewidth}@{}}
    #1 & #2 & #3 & #4 & #5
  \end{tabular}%
  \par\nobreak\vskip 2pt\hrule height .3pt width \linewidth\relax\smallskip}
\def\wmcapmappinghead{%
  \wmcapmappingcells{\textbf{Benchmark}}{\textbf{Task group}}{\textbf{Output / protocol}}{\textbf{Subset or metric}}{\textbf{Use}}\nobreak}
\clearpage
\wmcapmappinggroup{C1. Visual Quality}
\wmcapmappinghead
\wmcapmappingrow{RBench}{Perceptual quality of generated video; Conditioned robot video generation}{Visual Quality}{Pending}
\wmcapmappingrow{VBench-2.0 T2V}{Perceptual quality of generated video; Text-to-video generation}{Human Anatomy}{Pending}
\wmcapmappingrow{WBench}{Perceptual quality of generated video; Multi-turn controlled video generation}{imaging\_\allowbreak{}quality; aesthetic\_\allowbreak{}quality}{Scored}
\wmcapmappingrow{WBench}{Perceptual quality of generated video; Multi-turn controlled video generation}{temporal\_\allowbreak{}flickering}{Supplementary}
\wmcapmappingrow{WBench}{Perceptual quality of generated video; Multi-turn controlled video generation}{hpsv3\_\allowbreak{}quality}{Pending}
\wmcapmappingrow{WBench}{Perceptual quality of generated video; Multi-turn controlled video generation}{photometric\_\allowbreak{}consistency}{Pending}
\wmcapmappingrow{WorldModelBench}{Perceptual quality of generated video; T2V or I2V, evaluated separately}{Common Sense: frame and temporal quality, by input mode}{Pending}
\wmcapmappinggroup{C2. Setting and Control Adherence}
\wmcapmappinghead
\wmcapmappingrow{DreamGen}{Content and instruction adherence; Conditioned manipulation video generation}{Instruction Following (IF)}{Scored}
\wmcapmappingrow{EWMBench}{Content and instruction adherence; Manipulation video generation}{BLEUScore; CLIPScore; logic\_\allowbreak{}constraints (semantics)}{Pending}
\wmcapmappingrow{PhyGround}{Content and instruction adherence; Text-and-image-to-video generation}{SA (alignment to the text prompt)}{Pending}
\wmcapmappingrow{RBench}{Content and instruction adherence; Conditioned robot video generation}{Task adherence for single-arm, dual-arm, humanoid and quadruped; completion for common manipulation and multi-entity collaboration; event completion for long-horizon sequences}{Pending}
\wmcapmappingrow{VBench-2.0 T2V}{Content and instruction adherence; Text-to-video generation}{Composition; Dynamic Spatial Relationship; Dynamic Attribute; Human Interaction; Complex Plot}{Pending}
\wmcapmappingrow{WBench}{Content and instruction adherence; Multi-turn controlled video generation}{scene\_\allowbreak{}adherence; subject\_\allowbreak{}adherence}{Scored}
\wmcapmappingrow{WorldModelBench}{Content and instruction adherence; T2V or I2V, evaluated separately}{Instruction Following, separately for T2V and I2V}{Pending}
\wmcapmappingrow{WBench}{Control and edit adherence; Multi-turn controlled video generation}{navigation\_\allowbreak{}trajectory; navigation\_\allowbreak{}accuracy; navigation\_\allowbreak{}consistency; event\_\allowbreak{}edit\_\allowbreak{}adherence; subject\_\allowbreak{}action\_\allowbreak{}adherence; perspective\_\allowbreak{}switch\_\allowbreak{}adherence}{Pending}
\wmcapmappingrow{WorldOlympiad}{Control and edit adherence; Chunked controlled video generation}{Interaction; CLIP}{Pending}
\wmcapmappinggroup{C3. World State Representation}
\wmcapmappinghead
\wmcapmappingrow{CV-Bench}{Object and spatial understanding; Image-based QA}{Count, Relation (2D); Depth, Distance (3D)}{Scored}
\wmcapmappingrow{EmbSpatial-Bench}{Object and spatial understanding; Egocentric visual QA}{above, under, left, right, close, far}{Scored}
\wmcapmappingrow{MMSI-Bench}{Object and spatial understanding; Multi-view QA}{Attribute (Appr., Meas.); positional relationships (Cam.--Cam., Cam.--Obj., Cam.--Reg., Obj.--Obj., Obj.--Reg., Reg.--Reg.)}{Supplementary}
\wmcapmappingrow{PhysBench}{Object and spatial understanding; Image/video QA}{number, size, depth, distance, location, color}{Supplementary}
\wmcapmappingrow{VSI-Bench}{Object and spatial understanding; Scan-video QA}{Absolute and relative distance, counting, relative direction, object size, room size}{Supplementary}
\wmcapmappingrow{Video-MME-v2}{Object and spatial understanding; Video QA}{Basic Counting; Spatial Understanding}{Supplementary}
\wmcapmappingrow{Video-MME-v2}{Object and spatial understanding; Video QA}{Visual Recognition}{Pending}
\wmcapmappingrow{World-in-World}{Object and spatial understanding; Active embodied perception or simulation}{Active Recognition; object/spatial subset of Active Embodied QA}{Pending}
\wmcapmappingrow{PIO}{Referential grounding; Image-language grounding}{S1 object reference}{Supplementary}
\wmcapmappingrow{RBench}{Spatial structure in generated scenes; Conditioned robot video generation}{spatial\_\allowbreak{}relationship: spatial\_\allowbreak{}relation\_\allowbreak{}accuracy}{Pending}
\wmcapmappingrow{WBench}{Spatial structure in generated scenes; Multi-turn controlled video generation}{perspective\_\allowbreak{}consistency; geometric\_\allowbreak{}consistency; spatial\_\allowbreak{}consistency; gated\_\allowbreak{}spatial\_\allowbreak{}consistency}{Pending}
\wmcapmappingrow{WorldOlympiad}{Spatial structure in generated scenes; Chunked controlled video generation}{3D Consistency}{Pending}
\wmcapmappinggroup{C4. Temporal Dynamics}
\wmcapmappinghead
\wmcapmappingrow{EWMBench}{Motion and temporal generation; Manipulation video generation}{hsd; dyn; ndtw}{Scored}
\wmcapmappingrow{PhyGround}{Motion and temporal generation; Text-and-image-to-video generation}{PTV (plausibility of physical temporal order)}{Pending}
\wmcapmappingrow{RBench}{Motion and temporal generation; Conditioned robot video generation}{action\_\allowbreak{}execution; action\_\allowbreak{}coordination; Motion Smoothness (protocol)}{Pending}
\wmcapmappingrow{VBench-2.0 T2V}{Motion and temporal generation; Text-to-video generation}{Motion Order Understanding}{Pending}
\wmcapmappingrow{WBench}{Motion and temporal generation; Multi-turn controlled video generation}{motion\_\allowbreak{}smoothness}{Supplementary}
\wmcapmappingrow{WBench}{Motion and temporal generation; Multi-turn controlled video generation}{dynamic\_\allowbreak{}degree}{Reference}
\wmcapmappingrow{CLEVRER}{Temporal understanding; Video-event QA}{Predictive questions on future events}{Pending}
\wmcapmappingrow{MMSI-Bench}{Temporal understanding; Multi-view QA}{Motion (Cam.); Motion (Obj.)}{Supplementary}
\wmcapmappingrow{VSI-Bench}{Temporal understanding; Scan-video QA}{Object appearance order}{Supplementary}
\wmcapmappingrow{Video-MME-v2}{Temporal understanding; Video QA}{Event Sequence Ordering; Motion Trajectory Estimation; Temporal Action Localization}{Supplementary}
\wmcapmappingrow{Video-MME-v2}{Temporal understanding; Video QA}{Entity Attribute Change Detection; Entity Existence Change Detection; Fine-Grained Action Recognition; Future Event Prediction; Motion Properties Analysis; Object Appearance Ordering; Repetitive Action Counting; Scene Transformation Detection; Temporal Periodicity Detection}{Pending}
\wmcapmappinggroup{C5. Physical Reasoning and Plausibility}
\wmcapmappinghead
\wmcapmappingrow{DreamGen}{Physical generation; Conditioned manipulation video generation}{Physics Alignment (PA)}{Scored}
\wmcapmappingrow{PhyGround}{Physical generation; Text-and-image-to-video generation}{gravity, inertia, momentum, impenetrability, collision, material; buoyancy, displacement, flow\_\allowbreak{}dynamics, boundary\_\allowbreak{}interaction, fluid\_\allowbreak{}continuity; reflection, shadow}{Pending}
\wmcapmappingrow{Physics-IQ}{Physical generation; Image-conditioned video continuation}{Continuation of physical experiments}{Scored}
\wmcapmappingrow{Physics-IQ}{Physical generation; Image-conditioned video continuation}{Spatial, spatiotemporal and weighted spatial IoU; MSE}{Reference}
\wmcapmappingrow{RBench}{Physical generation; Conditioned robot video generation}{Physical plausibility for four embodiments; manipulation\_\allowbreak{}feasibility in spatial\_\allowbreak{}relationship}{Pending}
\wmcapmappingrow{VBench-2.0 T2V}{Physical generation; Text-to-video generation}{Mechanics; Thermotics; Material; Motion Rationality}{Pending}
\wmcapmappingrow{WBench}{Physical generation; Multi-turn controlled video generation}{visual\_\allowbreak{}plausibility}{Pending}
\wmcapmappingrow{WorldModelBench}{Physical generation; T2V or I2V, evaluated separately}{Newton's first law; mass conservation and solid mechanics; fluids; impenetrability; gravitation}{Pending}
\wmcapmappingrow{WorldOlympiad}{Physical generation; Chunked controlled video generation}{Physical track}{Scored}
\wmcapmappingrow{PhysBench}{Physical understanding; Image/video QA}{collision, fluid, mass, throwing, temperature, chemistry}{Scored}
\wmcapmappingrow{PhysBench}{Physical understanding; Image/video QA}{air, light}{Pending}
\wmcapmappinggroup{C6. Causal and Counterfactual Reasoning}
\wmcapmappinghead
\wmcapmappingrow{CLEVRER}{Causal and counterfactual understanding; Video-event QA}{Explanatory and counterfactual questions}{Scored}
\wmcapmappingrow{Video-MME-v2}{Causal and counterfactual understanding; Video QA}{Causal Reasoning; Counterfactual Reasoning}{Supplementary}
\wmcapmappingrow{WBench}{Causal fidelity of generated events; Multi-turn controlled video generation}{causal\_\allowbreak{}fidelity}{Supplementary}
\wmcapmappinggroup{C7. World State Consistency}
\wmcapmappinghead
\wmcapmappingrow{EWMBench}{Scene persistence (temporal span unverified); Manipulation video generation}{scene\_\allowbreak{}consistency}{Pending}
\wmcapmappingrow{PhyGround}{State persistence in generated video; Text-and-image-to-video generation}{persistence}{Pending}
\wmcapmappingrow{RBench}{State persistence in generated video; Conditioned robot video generation}{Robot-subject stability; object, manipulator and entity consistency}{Pending}
\wmcapmappingrow{STEVO-Bench}{State persistence in generated video; Video generation with observation control}{Hidden-state evolution following occlusion and trigger}{Scored}
\wmcapmappingrow{STEVO-Bench}{State persistence in generated video; Video generation with observation control}{Control and conditional evolution; native joint result uses occlusion, trigger, artifact check, coherence and state evolution.}{Reference}
\wmcapmappingrow{STEVO-Bench}{State persistence in generated video; Video generation with observation control}{Task metadata: animal, causal\_\allowbreak{}mechanism, causal\_\allowbreak{}reasoning, human\_\allowbreak{}behavior, kinematics, relational\_\allowbreak{}state, scalar\_\allowbreak{}state, scalar\_\allowbreak{}state\_\allowbreak{}change, spatial\_\allowbreak{}kinematics, structural\_\allowbreak{}transformation, transformational\_\allowbreak{}state\_\allowbreak{}change.}{Reference}
\wmcapmappingrow{VBench-2.0 T2V}{State persistence in generated video; Text-to-video generation}{Instance Preservation; Human Identity; Human Clothes}{Pending}
\wmcapmappingrow{WBench}{State persistence in generated video; Multi-turn controlled video generation}{background\_\allowbreak{}consistency; subject\_\allowbreak{}consistency}{Pending}
\wmcapmappingrow{WBench}{State persistence in generated video; Multi-turn controlled video generation}{segment\_\allowbreak{}continuity}{Supplementary}
\wmcapmappingrow{Video-MME-v2}{State tracking across time; Video QA}{Entity Persistence Tracking}{Pending}
\wmcapmappinggroup{C8. Goal Achievement and Downstream Utility}
\wmcapmappinghead
\wmcapmappingrow{CALVIN}{Closed-loop execution; Language-conditioned robot control}{Sequences of 1--5 language-conditioned subtasks (SR1--SR5)}{Supplementary}
\wmcapmappingrow{CALVIN}{Closed-loop execution; Language-conditioned robot control}{Average completed sequence length}{Reference}
\wmcapmappingrow{LIBERO}{Closed-loop execution; Closed-loop robot control}{Language-conditioned robot tasks}{Scored}
\wmcapmappingrow{RoboDojo / Sim}{Closed-loop execution; Closed-loop robot simulation}{Simulated robot tasks}{Scored}
\wmcapmappingrow{RoboDojo / Sim}{Closed-loop execution; Closed-loop robot simulation}{Avg Score}{Reference}
\wmcapmappingrow{RoboTwin 2.0}{Closed-loop execution; Closed-loop bimanual control}{Randomized/Hard SR, including the confirmed OpenWAM C2R value}{Scored}
\wmcapmappingrow{RoboTwin 2.0}{Closed-loop execution; Closed-loop bimanual control}{Full SR and other separately reported C2R results}{Supplementary}
\wmcapmappingrow{World-in-World}{Closed-loop execution; Active embodied perception or simulation}{Image-Goal Navigation; Robotic Manipulation}{Pending}
\wmcapmappingrow{PIO}{Goal-conditioned grounding; Image-language grounding}{S2 task-centric grounding: target region given a goal}{Pending}
\wmcapmappingrow{VLABench}{Offline planning; Scene-to-plan prediction}{Non-interactive skill planning: CommenSence, Complex, M\&T, PhysicsLaw, Semantic and Spatial (archive labels).}{Supplementary}
\wmcapmappingrow{VSI-Bench}{Offline planning; Scan-video QA}{Route-planning question}{Pending}
\wmcapmappinggroup{Cross-capability and protocol checks}
\wmcapmappinghead
\wmcapmappingrow{CLEVRER}{Mixed or unresolved; Video-event QA}{Descriptive questions on counts, existence and attributes, including event-dependent queries}{Reference}
\wmcapmappingrow{EWMBench}{Mixed or unresolved; Manipulation video generation}{diversity; overall}{Reference}
\wmcapmappingrow{MMSI-Bench}{Mixed or unresolved; Multi-view QA}{MSR (multi-step spatial reasoning)}{Reference}
\wmcapmappingrow{PIO}{Mixed or unresolved; Image-language grounding}{Subclass labels: object, object part, restriction, afd, contact, predict, recommend, safety}{Reference}
\wmcapmappingrow{PhysBench}{Mixed or unresolved; Image/video QA}{attribute, manipulation, motion, others, viewpoint}{Reference}
\wmcapmappingrow{RBench}{Mixed or unresolved; Conditioned robot video generation}{visual\_\allowbreak{}reasoning\_\allowbreak{}accuracy; anomaly\_\allowbreak{}check; task\_\allowbreak{}composite; total}{Reference}
\wmcapmappingrow{VBench-2.0 T2V}{Mixed or unresolved; Text-to-video generation}{Diversity; R059 excludes Camera Motion, Multi-View Consistency and Complex Landscape}{Reference}
\wmcapmappingrow{Video-MME-v2}{Mixed or unresolved; Video QA}{Audio-Guided Visual Description; Collective Dynamics Analysis; Counterintuitive Comprehension; Cross-Modal Semantic Consistency; Dyadic Interaction Dynamics; General Skills Acquisition; High-Order Narrative Deconstruction; Individual Social Cognition; Narrative Cloze Inference; Narrative Turning Point Detection; Numerical Calculation; Professional Knowledge Acquisition; Symbolic/Metaphorical Interpretation; Vision-Guided Audio Description; Visual-Audio Collaborative Reasoning}{Reference}
\wmcapmappingrow{WBench}{Mixed or unresolved; Multi-turn controlled video generation}{overall; navi\_\allowbreak{}overall; quality; interaction; consistency; physical}{Reference}
\wmcapmappingrow{World-in-World}{Mixed or unresolved; Active embodied perception or simulation}{Active-QA path-adjusted performance; four-task aggregate}{Reference}
\wmcapmappingrow{WorldOlympiad}{Mixed or unresolved; Chunked controlled video generation}{Overall track aggregate}{Reference}
\endgroup

\clearpage
\section{Evaluation Weighting Scheme}
\label{app:evaluation-weights}
% @xingyu
We set benchmark weights based on citation counts and release dates to account for both academic impact and recency, balancing established benchmarks with newer ones. Each of the four task categories (T1 through T4) receives an equal 25\% of the total weight. Within each category, individual shares are assigned according to these two factors and rounded to multiples of 5\% so that they sum to 100\%. Each benchmark's overall weight is then the product of its share within the category and the 25\% category weight. Since citation counts and recency change over time, we will update these weights periodically. Table~\ref{tab:benchmark_weights} lists the current benchmark weights.

\begin{table}[!htbp]
    \centering
    \caption{
        Current weights for all 24 benchmarks across the four task categories (T1 through T4). Each category receives 25\% of the total weight, and shares within each category are set in multiples of 5\%.
    }
    \label{tab:benchmark_weights}
    \small
    \setlength{\tabcolsep}{6pt}
    \renewcommand{\arraystretch}{1.08}
    \begin{tabular}{lrr}
        \toprule
        Benchmark & Category Share (\%) & Overall Weight (\%) \\
        \midrule
        \multicolumn{3}{l}{\textbf{\textsc{T1}} (25.00\%)} \\
        \addlinespace[2pt]
        Video-MME-v2 & 20 & 5.00 \\
        PhysBench & 10 & 2.50 \\
        CV-Bench & 10 & 2.50 \\
        EmbSpatial-Bench & 5 & 1.25 \\
        PIO & 10 & 2.50 \\
        CLEVRER & 5 & 1.25 \\
        MMSI-Bench & 15 & 3.75 \\
        VSI-Bench & 15 & 3.75 \\
        VLABench & 10 & 2.50 \\
        \addlinespace[3pt]
        \midrule
        \multicolumn{3}{l}{\textbf{\textsc{T2}} (25.00\%)} \\
        \addlinespace[2pt]
        VBench-2.0 & 35 & 8.75 \\
        WorldModelBench & 25 & 6.25 \\
        PhyGround & 30 & 7.50 \\
        Physics-IQ & 10 & 2.50 \\
        \addlinespace[3pt]
        \midrule
        \multicolumn{3}{l}{\textbf{\textsc{T3}} (25.00\%)} \\
        \addlinespace[2pt]
        STEVO-Bench & 15 & 3.75 \\
        WBench & 20 & 5.00 \\
        EWMBench & 10 & 2.50 \\
        DreamGen Bench & 15 & 3.75 \\
        WorldOlympiad & 10 & 2.50 \\
        RBench & 15 & 3.75 \\
        World-in-World & 15 & 3.75 \\
        \addlinespace[3pt]
        \midrule
        \multicolumn{3}{l}{\textbf{\textsc{T4}} (25.00\%)} \\
        \addlinespace[2pt]
        CALVIN & 15 & 3.75 \\
        LIBERO & 10 & 2.50 \\
        RoboTwin 2.0 & 40 & 10.00 \\
        RoboDojo & 35 & 8.75 \\
        \addlinespace[3pt]
        \midrule
        \textbf{Total} & -- & \textbf{100.00} \\
        \bottomrule
    \end{tabular}
\end{table}

\clearpage

\section{Details of the Evaluation Framework}
\label{app:framework-details}

This appendix provides technical details of WorldAAKit's design and implementation, including protocol definitions, compatibility checking, stage execution, caching semantics, and result organization.

\subsection{Protocol Specifications}

A protocol defines a complete contract between model and benchmark, comprising inputs, outputs, their formats, and execution semantics. Let $P(m)$ denote the protocols implemented by model $m$, and $A(b)$ the protocols accepted by benchmark $b$. For protocols with optional capabilities, let $F_m(\pi)$ and $F_b(\pi)$ denote the flags supported by $m$ and required by $b$ under protocol $\pi$. The pair $(m,b)$ is evaluable if and only if
\begin{equation}
\exists\,\pi \in P(m)\cap A(b)\quad\text{such that}\quad F_b(\pi)\subseteq F_m(\pi).
\end{equation}

WorldAAKit includes 22 protocols spanning four families:
\begin{itemize}[leftmargin=*,itemsep=2pt]
\item \texttt{chat}: Text-based question answering (1 protocol)
\item \texttt{generation.*}: Image and video synthesis conditioned on text, images, or camera trajectories. The family contains 9 protocols.
\item \texttt{robot.<env>.*}: Action outputs in simulation environments, with environment-specific action spaces and observation modalities (11 protocols, e.g., \texttt{robot.robodojo.joint})
\item \texttt{service.*}: Endpoint-based evaluation where the benchmark calls a model-exposed service (1 protocol)
\end{itemize}

Each robot protocol fixes coordinate frames, units, rotation conventions (e.g., axis-angle vs.\ Euler angles or quaternions), gripper encoding, control frequency, and episode reset behavior. \texttt{robot.libero.ee\discretionary{-}{}{-}delta\discretionary{-}{}{-}pose}, for example, specifies 7-DoF end-effector delta poses in the base frame with 3D axis-angle rotations and gripper commands at 20~Hz (matching LIBERO's \texttt{OSC\_POSE} interface), while \texttt{robot.calvin.relative\discretionary{-}{}{-}actions} specifies 7-DoF relative end-effector (TCP) pose deltas with binary gripper commands at 30~Hz.

\subsection{Stage Execution and Caching}

An evaluation plan consists of three stages for static benchmarks or replaces \texttt{predict} with \texttt{rollout} for interactive tasks. Each stage has a declared identity used for caching:
\begin{equation}
h_s = H\!\left(\sigma_s,\ \kappa_s(m,b),\ \delta(I_s)\right),
\end{equation}
where $H$ is a cryptographic hash, $\sigma_s$ is the stage definition, $\kappa_s(m,b)$ is the model and benchmark identity restricted to options affecting stage $s$, and $\delta(I_s)$ is a content digest of stage inputs.

Options are tagged with a \emph{scope} that determines cache invalidation:
\begin{itemize}[leftmargin=*,itemsep=2pt]
\item \texttt{cases} scope: Invalidates all downstream stages (data version, subset selection)
\item \texttt{predict} scope: Invalidates prediction and evaluation (model checkpoint, generation parameters)
\item \texttt{evaluate} scope: Invalidates only evaluation (judge model, scoring threshold)
\item \texttt{runtime} scope: Invalidates nothing (device ID, memory fraction, port)
\end{itemize}

A stage with status \texttt{completed}, \texttt{cached}, or \texttt{skipped} is reusable. Failed or blocked stages are never cached. Within a stage, partial progress is preserved: completed samples are matched by case identifier, asynchronous API receipts are stored and recovered, and finished episodes are not repeated.

\subsection{Run Directory Organization}

Each run produces a self-contained directory:
\begin{itemize}[leftmargin=*,itemsep=2pt]
\item \texttt{plan.json}: Resolved execution plan with stage dependencies
\item \texttt{scorecard.json}: Status of each stage (executed, reused, failed)
\item \texttt{result.json}: Metrics, per-sample judgements, coverage statistics
\item \texttt{config\_fingerprint.json}: Configuration hash and version identifiers
\item \texttt{model\_identity.json} / \texttt{benchmark\_identity.json}: Declared identities
\item \texttt{event\_log.jsonl}: Append-only log of execution events
\item \texttt{artifacts/}: Content-addressed storage of predictions and intermediate outputs
\item \texttt{logs/}: Process logs from model and benchmark plugins
\end{itemize}

Inputs and outputs are stored by content hash, enabling provenance tracking from each reported metric to the files that produced it. The directory is transferable: \texttt{--predictions-from DIR} reads saved predictions without requiring model weights or runtime.

\subsection{Coverage and Reporting}

Coverage is computed as:
\begin{equation}
\text{Coverage} = \frac{\text{scored cases}}{\text{selected cases}}.
\end{equation}

Each result reports:
\begin{itemize}[leftmargin=*,itemsep=2pt]
\item Selected cases (from data)
\item Scored cases (with valid predictions)
\item Rejected cases (content filter, protocol violation)
\item Skipped cases (approved exclusion)
\item Incomplete groups (multi-output tasks with partial predictions)
\end{itemize}

No aggregate score is produced if all selected cases are excluded. Robot benchmarks additionally report episode counts, task coverage, and claim level (reproduction vs.\ diagnostic). All robot results currently set \texttt{official\_comparable: false} because numerical agreement with published leaderboards has not been verified. WorldAAKit reproduces official harnesses but does not claim leaderboard parity.

\clearpage
\section{Evaluation Implementation Details}
\label{app:implementation-details}

Unless otherwise specified, all models in \mbox{WorldAA} are evaluated on the standard official evaluation splits using each benchmark's standard evaluation protocol. For closed-source video generation models (e.g., Seedance~2.5 and MUSE-Video), a small number of queries refused by provider safety or copyright filters are excluded from aggregation by default, and scores are computed over the remaining valid outputs. Below we document benchmark-specific implementation details, judge configurations, subset sampling rules, protocol adaptations, and externally sourced official results across T1--T4.

\subsection{T1: World Understanding}
\label{app:impl-t1}

All nine T1 benchmarks are evaluated on their standard official evaluation splits for every model, with two protocol notes:
\begin{itemize}
    \item \textbf{CLEVRER subset for high-cost API models.} Due to API evaluation cost, Claude-fable-5.2 and GPT-6 Astra are evaluated on a sampled subset of CLEVRER, whereas all other evaluated models are tested on the full benchmark.
    \item \textbf{VLABench.} Foundation models are evaluated under the static planning protocol.
\end{itemize}

\subsection{T2: World Generation and Prediction}
\label{app:impl-t2}

\begin{itemize}
    \item \textbf{VBench-2.0.} All models are evaluated using the original prompts, with 20 generations per prompt on the Diversity dimension. On all other dimensions, Wan2.2~A14B, Cosmos~3, and MiniMax~H3 use 3 generations per prompt (3,860 videos total), whereas API models (Seedance~2.5 and MUSE-Video) use 1 generation per prompt (1,420 videos total).
    \item \textbf{WorldModelBench and PhyGround.} Both benchmarks follow their official evaluation suites and default pipelines. On PhyGround, overall scores are computed automatically using \texttt{PhyJudge-9B}.
    \item \textbf{Physics-IQ Verified.} All reported models are evaluated on the full set of 198 generation tasks. By default, we use the official base prompt (\emph{base BPP}) across models (Cosmos~3 Nano~16B, MiniMax~H3, Wan2.2~A14B, LingBot-World~2.0, Seedance~2.5, VPP2, and MUSE-Video). Because NVIDIA's published reference results for Cosmos~3 Super~64B and Cosmos~3 Edge~4B use expanded prompts, we evaluate those two variants with NVIDIA's publicly released frozen expanded BPP prompts to align with their official reporting setup. Accordingly, Super and Edge are not strictly prompt-matched with the base-BPP models.
\end{itemize}

\subsection{T3: Interactive World Response}
\label{app:impl-t3}

\begin{itemize}
    \item \textbf{STEVO-Bench.} We evaluate on the 221 publicly released tasks. Whereas the official leaderboard uses Gemini as the judge, we adopt \texttt{Qwen3.8-Flash-Next} as a unified multimodal judge. Absolute scores are therefore not directly comparable to Gemini-judged official numbers, though relative model rankings remain informative. Following the paper's joint pass criterion, a rollout is counted as successful only when all five submetrics pass simultaneously (observation control, action control, state evolution, and scene consistency pass with no physical anomalies, where state evolution requires unanimous 3/3 votes and the remaining four use majority voting), and the joint success rate uses all 221 tasks as a fixed denominator.
    \item \textbf{RBench.} Following the official Qwen-judged leaderboard configuration (to maintain alignment with Wan's official Qwen-judged score), we evaluate on the 650-input benchmark using \texttt{Qwen3-VL-235B-A22B-Instruct} as the judge, with a single generation per input rather than averaging over three generations as in the original paper.
    \item \textbf{WBench.} The full benchmark comprises 289 multi-turn cases (158 navigation cases). We use \texttt{Kimi~K2.6} as the VLM judge and \texttt{pavrm-qwen3vl-a3b} as the visual plausibility judge. Because LingBot-World~2.0 and Matrix-Game~3.5 only support navigation trajectories, their interaction scores cover navigation cases only, and Matrix-Game~3.5's Overall score is computed as the equal-weight mean of the five top-level dimensions.
    \item \textbf{EWMBench, DreamGen Bench, and WorldOlympiad.} EWMBench evaluates 21 episodes with 3 trials each (63 videos total) using DINOv2, YOLO-World, CLIP, and \texttt{Qwen2.5-VL-7B} as the caption judge. DreamGen Bench uses the 126 publicly released items across the three \texttt{EVAL-175} splits (\texttt{gr1\_object}, \texttt{gr1\_behavior}, \texttt{gr1\_env}), scored with \texttt{Qwen2.5-VL-7B} (IF, primary metric) and \texttt{VideoCon-Physics} (PA). WorldOlympiad spans three domains (\texttt{general}, \texttt{gaming}, \texttt{embodied}) and uses \texttt{Qwen3-VL-8B}, SAM3, DA3, and CLIP interaction scoring.
    \item \textbf{World-in-World.} Closed-loop evaluation uses \texttt{Qwen2.5-VL-72B-Instruct-AWQ} as the default planner and responder across all four subtasks. Seedance~2.5 and MUSE-Video are evaluated on the same fixed subset of sample size 54, randomly sampled from the full set. A-EQA uses a model judge, \texttt{GPT-5.6 Sol}, to score open-ended answers. The composite score is the unweighted mean of the four subtask scores.
\end{itemize}

\subsection{T4: Action, Planning, and Task Utility}
\label{app:impl-t4}

Across T4 benchmarks, embodied models (world models, WAMs, and VLAs) are SFT-trained on each benchmark's official training data, whereas foundation models are evaluated zero-shot. On LIBERO, RoboTwin~2.0, and RoboDojo, subset evaluations cover all tasks and reduce only the per-task budget to the first 10 episodes.

\begin{itemize}
    \item \textbf{CALVIN.} SFT models (including Cosmos~3 and OpenWAM-$\alpha$) are evaluated on the \texttt{ABC$\rightarrow$D} split. GPT-6 Astra and Claude-fable-5.2 are evaluated on a subset of 200 task chains.
    \item \textbf{LIBERO.} Zero-shot foundation models are evaluated via a shared closed-loop feedback controller (\texttt{libero-feedback}, protocol A/A1) with ground-truth simulator depth queries. GPT-6 Astra and Claude-fable-5.2 are evaluated on the 10-episode-per-task subset (400 episodes across 40 tasks).
    \item \textbf{RoboTwin~2.0.} SFT models are trained on \texttt{demo\_clean} (2,500 trajectories) and evaluated on \texttt{demo\_randomized} (Hard), while zero-shot foundation models are evaluated via the RoboDawn zero-shot harness. GPT-6 Astra, Claude-fable-5.2, Kimi~K3.1~pro, MiniMax~M3.1~Flash, and DeepSeek-V4.1-Flash are evaluated on the 10-episode-per-task subset (500 episodes across 50 tasks).
    \item \textbf{RoboDojo (Sim).} In-house RoboDojo evaluations use the updated \texttt{c3af1ac} evaluation release; GPT-6 Astra adopts the externally reported RoboProbe result (2,100 episodes), and Claude-fable-5.2 adopts Anthropic's officially reported score. Kimi~K3.1~pro, MiniMax~M3.1~Flash, Qwen3.8-27B, and DeepSeek-V4.1-Flash are evaluated on the 10-layout-per-task subset across all 42 tasks.
\end{itemize}